\ifdefined\pdfobjcompresslevel
\input{glyphtounicode}
\fi
\documentclass{fairmeta}
\usepackage{template}
\definecolor{ink}{HTML}{183746}
\definecolor{sea}{HTML}{08796F}
\definecolor{lake}{HTML}{23599A}
\definecolor{rust}{HTML}{AC501C}
\definecolor{slate}{HTML}{506776}
\definecolor{gridline}{HTML}{C7D5DC}
\colorlet{mint}{sea!8}
\colorlet{sky}{lake!7}
\colorlet{sand}{rust!8}
\colorlet{mist}{ink!5}
\color{black}
\colorlet{metafg}{black}
\definecolor{reportlink}{HTML}{13393C}
\colorlet{metalinkgray}{reportlink}
\hypersetup{allcolors=reportlink,linktoc=all}
\bibpunct{\textcolor{reportlink}{[}}{\textcolor{reportlink}{]}}{\textcolor{reportlink}{,}}{n}{,}{,}

\newcommand{\hd}[1]{{\sffamily\bfseries\color{black}#1}}

\newcommand{\subhead}[1]{\par\addvspace{6pt}\noindent\hd{#1}\quad\ignorespaces}

\newcommand{\reportart}[1]{\includegraphics[width=\linewidth]{figures/pdf/#1.pdf}}
\newcommand{\paperfigure}[3]{\begin{figure}[H]\centering\reportart{#1}\caption{#2}\label{fig:#3}\end{figure}}
\renewcommand{\arraystretch}{1.13}
\newcommand{\benchmarkstyle}{\footnotesize\setlength{\tabcolsep}{0.8pt}\renewcommand{\arraystretch}{1.16}}
\newcommand{\ours}[1]{\textcolor{sea}{\textbf{#1}}}

\newcommand{\benchmarkhead}[2]{%
  {\scriptsize\sffamily\bfseries\renewcommand{\arraystretch}{1.0}%
   \begin{tabular}{@{}c@{}}#1\\#2\end{tabular}}}
\newcommand{\litehead}{\ours{\benchmarkhead{MoBoT~0.5}{Lite}}}
\newcommand{\flashhead}{\ours{\benchmarkhead{MoBoT~0.5}{Flash}}}
\definecolor{rankInk}{HTML}{104C47}
\definecolor{rankFirst}{HTML}{97CEC3}
\definecolor{rankSecond}{HTML}{C7E5DD}
\definecolor{rankThird}{HTML}{E8F3EF}
\newcommand{\rankWidth}{3.55em}
\newcommand{\rankCell}[2]{%
  \begingroup\setlength{\fboxsep}{0pt}%
  \colorbox{#1}{\makebox[\rankWidth][c]{\rule[-.22em]{0pt}{1.13em}\textcolor{black}{\mdseries #2}}}%
  \endgroup}
\newcommand{\best}[1]{\rankCell{rankFirst}{\textcolor{rankInk}{\textbf{#1}}}}
\newcommand{\runnerup}[1]{\rankCell{rankSecond}{#1}}
\newcommand{\thirdscore}[1]{\rankCell{rankThird}{#1}}
\newcolumntype{Y}{>{\centering\arraybackslash}X}
\newenvironment{benchmarktable}[1]{%
  \tabularx{\linewidth}{@{}W{l}{\dimexpr102pt-\tabcolsep\relax}|#1}
  \toprule
}{%
  \bottomrule
  \endtabularx
}

\hypersetup{pdftitle={ZYT-MoBoT-0.5: A Generalist Robot Mobility System},pdfauthor={ZYT AI Team},pdfsubject={Data construction and evaluation for robot mobility},pdfkeywords={robot navigation, embodied agents}}
\title{\resizebox{\linewidth}{!}{ZYT-MoBoT-0.5: A Generalist Robot Mobility System}}
\author{\protect\hyperref[sec:author-list]{ZYT AI Team}}
\date{2026.12.31}
\metadata[Project page]{\url{https://zyt-aim.github.io/ZYT-MoBoT-0.5/}}
\correspondence{\email{embodied.ai@zyt.com}}
\titlecontents{section}[1.7em]
  {\addvspace{9pt}\large\sffamily\bfseries}
  {\contentslabel{1.7em}}{}{\hfill\contentspage}
\titlecontents{subsection}[4.3em]
  {\addvspace{3pt}}
  {\contentslabel{2.6em}}{}{\titlerule*[0.8em]{.}\contentspage}
\titlecontents{subsubsection}[7.5em]
  {\small}
  {\contentslabel{3.2em}}{}{\titlerule*[0.8em]{.}\contentspage}
\abstract{Recent advances in vision-language models have driven substantial progress in embodied navigation, particularly in instruction following and object search. However, specialized navigation models still struggle to interpret complex requests, plan long-horizon tasks and generalize to new environments. To extend the reasoning, planning and tool-use capabilities of general agents from the digital to the physical world, we strengthen spatial understanding and embodied reasoning in large models. We introduce the \textbf{MoBoT~Agent~System}, in which a mobility agent combines spatial reasoning with real-time motion control to navigate autonomously over long horizons. When needed, a general agent uses external tools to retrieve task-relevant information. We train two vision-language models for the mobility agent, \textbf{MoBoT~0.5~Flash} and \textbf{MoBoT~0.5~Lite}, each capable of navigating independently or collaborating on long-horizon tasks. To train these models, we build a simulation library of approximately 10k indoor and outdoor scenes, introduce interactive features and generate navigation trajectories for different robot embodiments. We supplement the training data with examples from the web and jointly train the models on navigation, spatial reasoning and driving data. MoBoT~0.5 achieves leading results on several navigation benchmarks, combining high success rates with low inference costs and demonstrating strong generalization to real-world out-of-distribution tasks.}
\begin{document}
\maketitle
\paperfigure{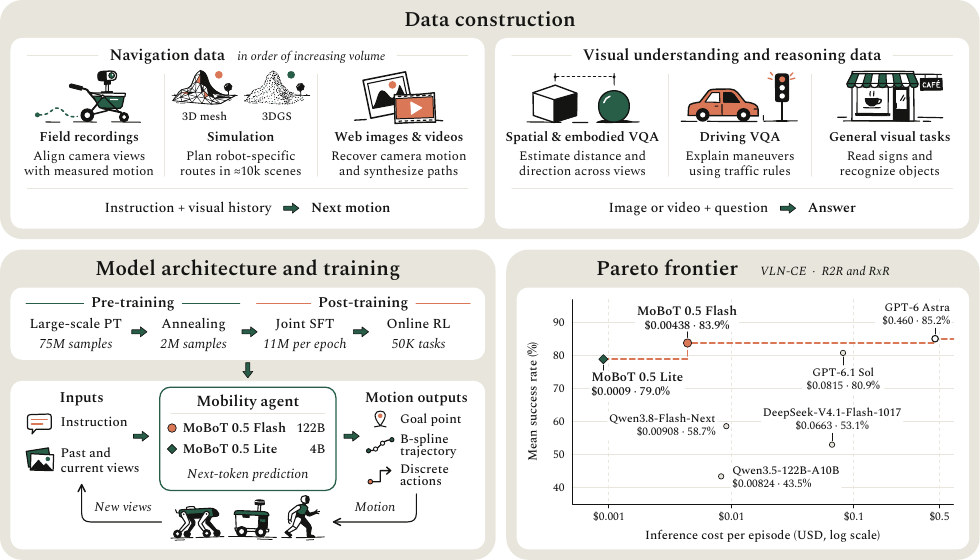}{\textbf{MoBoT~0.5 at a glance.}}{overview}
\clearpage
\begingroup
\color{reportlink}
\pdfbookmark[1]{Contents}{contents}
\tableofcontents
\endgroup
\clearpage
\section{Introduction}\label{sec:intro}
\noindent\textit{Actions are for the sake of things other than themselves.}\\*
\makebox[\linewidth][r]{\small --- Aristotle, \href{https://classics.mit.edu/Aristotle/nicomachaen.3.iii.html}{\emph{Nicomachean Ethics}}}

As a core capability of embodied agents, autonomous navigation integrates perception, spatial reasoning and motion control. Early navigation algorithms relied primarily on hand-crafted rules for path planning, motion control and obstacle avoidance~\cite{lumelsky1987path}. Researchers began training deep neural networks on demonstration trajectories to enable robots to navigate autonomously using language instructions and visual observations~\cite{anderson2018vision,ku2020room,gong2026abot}. \textit{We want robots to understand what people hope to accomplish when they make an everyday request.} To do so, robots must interpret the user's intent, infer the navigation goal and use observations of their surroundings to determine whether they have completed the task.

Specialized navigation models have made substantial progress on tasks such as instruction following and object search~\cite{gong2026abot,zhang2026compass1}, and lightweight models now offer low-cost, low-latency on-device inference~\cite{qwenrobotnav2026,lightorigins2026lightnav05}. However, when instructions impose multiple constraints or leave the navigation goal implicit, these models still struggle to infer the user's intent accurately. Even when these models correctly interpret the instructions, they still struggle to generalize to new environments, new tasks and previously unseen combinations of tasks. Long-horizon navigation also requires models to break instructions into subtasks, track progress and decide when to revise the plan as new observations arrive~\cite{zheng2026onflyonboardzeroshotaerial}. Limited general knowledge and tool use also make it difficult for these models to retrieve task-relevant information from the digital world and use it to guide navigation.

In recent years, agents powered by large models have made substantial progress in programming, web search and computer use, demonstrating strong capabilities in reasoning, planning and tool use~\cite{deepseek2026flash1017,openai2026sol,openai2026astra,qwen2026flashnext}. These capabilities enable agents to interpret complex requests, break down long-horizon tasks and revise plans based on execution feedback. We aim to extend the capabilities of agents so they can autonomously explore their surroundings and carry out tasks in the physical world just as they operate computers and use tools in the digital world~\cite{zhou2026worldwalker,zheng2026openxnav}.

To this end, we designed the \textbf{MoBoT~Agent~System}, which includes two vision-language models for robot mobility, \textbf{MoBoT~0.5~Flash} (122B) and \textbf{MoBoT~0.5~Lite} (4B). Either model can serve as the navigation policy of the system's mobility agent. The mobility agent combines spatial reasoning with real-time motion control to navigate autonomously over long horizons. Both models can generate motion commands for \mbox{\textbf{diverse robot embodiments}}. Flash is designed for tasks that demand stronger reasoning capabilities, while Lite offers lower inference latency. When both models are available, the mobility agent running Flash can delegate subtasks requiring frequent motion updates to a subagent running Lite. When needed, a general agent can use external tools to provide additional information, such as a route from AMap.

To train these two models, we combined real-world reconstructions and public 3D assets to construct a \textbf{large-scale} and \textbf{diverse} collection of approximately 10k simulated scenes spanning indoor and outdoor environments. We use 3D meshes or 3DGS to reproduce real environments and add \textbf{interactive} features such as elevator doors and access gates. We generate navigation trajectories for different robot embodiments in these scenes and supplement the training data with examples from the web. Because navigation decisions require spatial understanding and reasoning about dynamic environments, we jointly train the models on navigation, spatial reasoning and driving data. We first perform large-scale pre-training and annealing, followed by SFT and RL.
Our main contributions are summarized as follows:
\begin{itemize}
  \item \label{sec:tasks}\textbf{We introduce the MoBoT~Agent~System.} The mobility agent navigates autonomously over long horizons and supports multiple forms of motion output. The general agent retrieves task-relevant information from the digital world. Together, they enable robots to complete more complex long-horizon tasks.
  \item \textbf{We present a sophisticated pipeline for generating diverse data at scale.} It generates navigation trajectories for different robot embodiments. It also creates spatial reasoning questions from 3D scenes and pairs driving decisions with explanations based on traffic rules.
  \item \textbf{MoBoT~0.5 excels at robot navigation.} Across several navigation benchmarks, MoBoT~0.5 achieves leading results and combines high success rates with low inference costs. The system generalizes to real-world OOD tasks by combining familiar navigation skills and adapting its actions to new surroundings.
\end{itemize}

\section{System Architecture}\label{sec:architecture}
\begingroup
\titlespacing*{\subsection}{0pt}{10pt}{4pt}
\setlength{\intextsep}{6pt}
\setlength{\parskip}{3pt}
\subsection{System Overview}\label{sec:system-overview}
Long-horizon navigation requires sustained spatial reasoning and continuous adaptation to an evolving environment. The MoBoT~Agent~System brings these capabilities together within a mobility agent responsible for navigation throughout the task (Figure~\ref{fig:architecture}). The agent integrates user instructions with past and current visual observations to plan and execute routes autonomously. A general agent can supplement these inputs with external information. Either MoBoT~0.5~Flash or MoBoT~0.5~Lite can independently serve as the navigation policy. In a joint deployment, the mobility agent running Flash can delegate selected local maneuvers to a subagent running Lite. The same architecture accommodates different robot platforms, illustrated here by a four-wheeled delivery robot, a wheeled quadruped and a humanoid.

\paperfigure{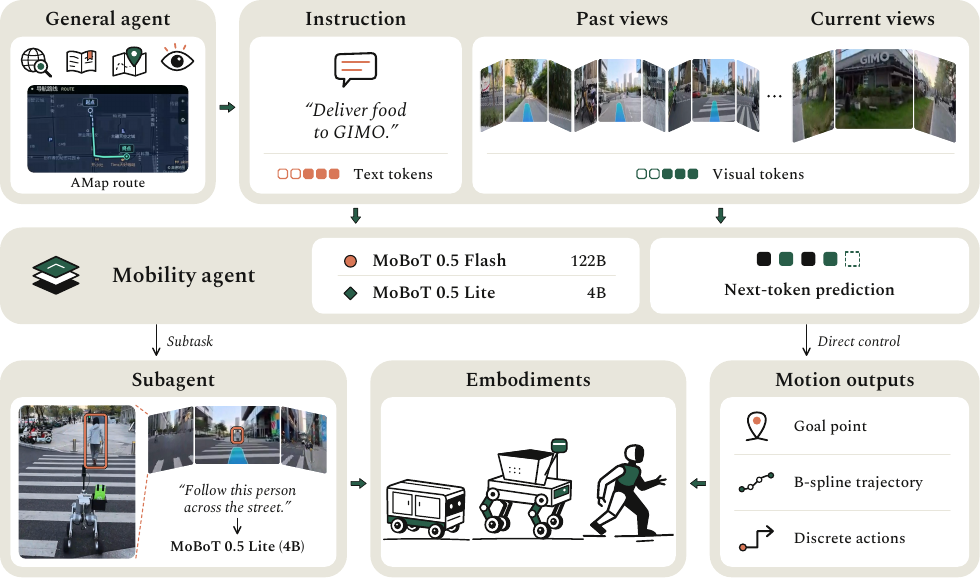}{\textbf{Long-horizon navigation with the Mobility Agent.} The General Agent can supply a reference route from AMap. The two paths show direct control (right) and subtask delegation (left). In the street crossing example, Flash asks a subagent running Lite to follow a pedestrian.}{architecture}

\subhead{Mobility agent.}
The mobility agent integrates spatial reasoning and motion control in a closed loop. As new observations become available, it tracks progress toward the destination, adapts its route to environmental changes, and determines when to stop.

We initialize MoBoT~0.5~Flash and MoBoT~0.5~Lite from Qwen3.5-122B-A10B and Qwen3.5-4B, respectively. To accommodate different camera configurations across robot embodiments, the mobility agent supports visual inputs from one, three, or four views, among other configurations. Both vision-language models encode natural language instructions as text tokens and visual observations from current and preceding time steps as visual tokens. Conditioned on these multimodal representations, each model employs next-token prediction to generate a goal point, a B-spline trajectory, or a sequence of discrete actions, depending on the robot's control interface.

\subhead{General agent.}\label{sec:general-agent}
The general agent supplements onboard perception with information from external sources. It can combine information from its spatial memory module with online mapping services and knowledge bases to disambiguate destinations and retrieve reference routes. An independent voice interface enables it to seek clarification from users or passersby during navigation. When visual confirmation is required, the general agent can employ vision tools to assess whether the observed scene matches the requested destination.

\subsection{Motion Control for the Mobility Agent}\label{sec:motion}
Robot embodiments vary in their onboard planning capabilities and low-level control interfaces. To accommodate this diversity, we equip both MoBoT~0.5~Flash and MoBoT~0.5~Lite with three complementary motion interfaces (Figure~\ref{fig:architecture}). Depending on the capabilities of the underlying embodiment, the mobility agent can specify a local navigation goal, generate a continuous trajectory, or issue a sequence of discrete actions.

\subhead{Goal points.}
For robots equipped with an onboard planner, the mobility agent specifies a local goal by selecting a pixel $(u,v)$ on visible, traversable ground in an egocentric view. For object-directed navigation, the selected point lies on the ground in front of the target object. Given the camera intrinsic matrix $K$ and the corresponding optical-axis depth $D(u,v)$, the execution module back-projects the selected pixel into the camera coordinate frame according to
\[
  \mathbf{p}_{\mathrm{cam}}=D(u,v)\,K^{-1}[u,\,v,\,1]^{\mathsf T}.
\]
The resulting 3D point is transformed into the robot's local coordinate frame and passed to its onboard planner for path generation. This formulation decouples visual goal selection from embodiment-specific path planning.

\subhead{B-spline trajectories.}
For smooth and continuous motion control, we parameterize the robot's forward speed and yaw rate jointly using B-splines. The mobility agent predicts a set of control points that define the velocity profile over the prediction horizon. With normalized time $\tau\in[0,1]$, the profile is expressed as
\[
  \mathbf{c}(\tau)=
  \begin{bmatrix}
    v(\tau)\\
    \omega(\tau)
  \end{bmatrix}
  =\sum_{i=0}^{n}N_{i,p}(\tau)\mathbf{c}_i,
\]
where $v(\tau)$ and $\omega(\tau)$ denote the forward speed and yaw rate, respectively, $\mathbf{c}_i$ is a two-dimensional control point, and $N_{i,p}(\tau)$ is the B-spline basis function of degree $p$. Integrating the resulting velocity profile over the prediction horizon yields a continuous trajectory in the robot's local frame. We represent each trajectory segment with 32 waypoints, with the final waypoint defining the local goal. Following collision checking, the validated trajectory is tracked by the robot's low-level controller.

\subhead{Discrete actions.}
The mobility agent predicts a sequence of actions drawn from a discrete action space comprising six primitives: \emph{move forward, move backward, turn left in place, turn right in place, stop,} and \emph{wait}. At each inference step, the robot executes an initial portion of the predicted sequence before the agent incorporates updated observations to generate the next sequence. This receding-horizon execution scheme reduces the frequency of model inference while preserving responsiveness to environmental changes.

\subsection{Multi-Agent Collaboration}\label{sec:collaboration}
The MoBoT~Agent~System supports two complementary forms of collaboration, enabling the mobility agent to leverage external information and delegate selected maneuvers while retaining responsibility for navigation throughout the task.

\subhead{External Information Acquisition.}
Complex navigation tasks may require contextual information beyond the robot's immediate observations. In the delivery scenario illustrated in Figure~\ref{fig:architecture}, the general agent retrieves a reference route to GIMO through AMap. Guided by this information, the mobility agent interprets the surrounding streetscape, identifies relevant landmarks, and adapts its route to local conditions. As the robot approaches the destination, the general agent can further assist in verifying arrival by matching the observed storefront against the requested destination.

\subhead{Adaptive Subtask Delegation.}
The mobility agent can either control the robot directly through the motion interfaces described in Section~\ref{sec:motion} or delegate a local maneuver to a subagent. Delegation is expressed through natural language instructions specifying the local goal and execution constraints, optionally accompanied by visual cues such as bounding boxes or reference points. Conditioned on these instructions and live observations, the subagent generates successive discrete actions or B-spline trajectories.

As the robot approaches a crosswalk, Flash can proactively switch to a pedestrian-following strategy and delegate the maneuver to a subagent running Lite (Figure~\ref{fig:architecture}, lower left). Flash identifies the target pedestrian with a bounding box and issues the instruction \emph{\textquotedblleft Follow this person across the street.\textquotedblright} Lite continuously tracks the designated pedestrian and adjusts the robot's speed and heading at high frequency to facilitate a safe crossing. Throughout execution, Flash monitors progress through the observations and status updates returned by Lite, determines when the crossing is complete, and resumes navigation toward GIMO.
\endgroup

\DeclareRobustCommand{\shortDataVolume}[1]{%
  \ifnum#1<999500
    \shortDataNumber{#1}{1000}~K%
  \else
    \shortDataNumber{#1}{1000000}~M%
  \fi}
\newcommand{\shortDataNumber}[2]{%
  \ifnum#1<\numexpr 995*#2/100\relax
    \pgfmathprintnumber[fixed,fixed zerofill,precision=1,assume math mode=true]{\fpeval{#1/#2}}%
  \else
    \the\numexpr #1/#2\relax
  \fi}
\section{Data Construction}\label{sec:data}\label{sec:datapipelines}\label{sec:pretraining-data}
Goal-conditioned navigation requires MoBoT~0.5 to reach different destinations from the same starting position. Even when two routes share an initial segment, the choice of goal can affect where the robot should turn or stop and how task success is defined. A single demonstration, however, provides direct supervision only for the sequence of actions taken to reach one particular goal.

To supervise more decisions from each demonstration, \textbf{we determine which labels remain valid when the task changes and which require regeneration and verification.} For visual question answering (VQA)~\cite{antol2015vqa,azuma2022scanqa}, scene geometry, object locations and cross-view correspondences often remain valid across goals. For navigation, we check whether the route and stop remain feasible for the new goal and robot embodiment~\cite{batra2020objectnav}. Since each action affects what the robot sees next~\cite{ross2011reduction}, we also collect supervision from the states it actually reaches.

For \textbf{navigation data}, we pair instructions and observation histories with the motion that should follow~\cite{gong2026abot}. For target following, the labels track the same individual across views. Search labels specify an object or region, while instruction and route following require intermediate actions and ordered landmarks, respectively. For \textbf{visual understanding and reasoning data}, we ask about the judgments behind these actions. The same street image can support a path to a shop entrance and a question about its visibility.

Section~\ref{sec:mobilityrecipe} describes how we sample training examples from these sources. We round counts independently in thousands (K) or millions (M) and compute averages and percentages from unrounded counts.

\subsection{Navigation Data}\label{sec:mobilitydata}
A general-purpose mobile robot must interpret goals in diverse environments and choose routes it can execute. Whether a robot can pass through a corridor depends on its dimensions, while the instruction determines where it should turn or stop. Learning these decisions requires both broad coverage of environments, embodiments and tasks and precise records of what the robot saw and how it moved at each decision point. A single data source rarely provides both.

\begin{figure}[!ht]\centering
\reportart{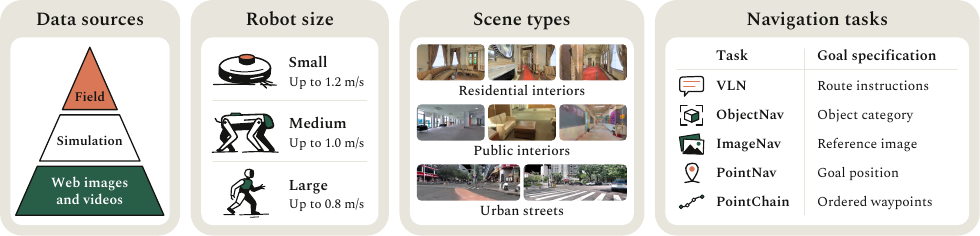}
\caption{\textbf{Navigation Data Pyramid and Coverage.} The pyramid shows increasing data volume from field recordings at the tip to web images and videos at the base. The AI-generated illustrations show robot size classes and their simulated speed limits.}\label{fig:navcoverage}
\end{figure}

We organize the navigation data for MoBoT~0.5 as a pyramid (Figure~\ref{fig:navcoverage}), with data volume increasing from the tip to the base. At the tip, \textbf{field recordings} pair visual observations with the measured motion of the recording platform. In the middle, \textbf{simulation} lets us vary the embodiment, goal and instruction within the same scene and record interactions with moving obstacles, expert corrections and exploration on long-horizon tasks. At the base, \textbf{web images and videos} extend coverage to a wider range of streets, storefronts and public spaces. We recover camera motion from consecutive frames and generate candidate paths to different goals from a single image.

The three sources offer complementary evidence for the same navigation decision. Consider a robot approaching a shop. Street images show where the entrance lies relative to the sign. Simulation lets us check which robots can fit through the entrance. Field recordings capture how a robot turns, slows down and stops as it approaches.

\subsubsection{Navigation Data from Field Recordings}
A robot's dimensions and motion constraints determine how much space it needs to turn. Camera placement and orientation determine which obstacles it can see. To capture how observations correspond to motion under these conditions, we record synchronized image sequences and trajectories using a teleoperated robot and a lightweight mobile platform.

\subhead{Field Collection across Platforms.}
On a teleoperated wheeled robot, we record camera images alongside onboard odometry during navigation demonstrations. To collect data more efficiently across a wider range of environments, we also use a lightweight camera cart adapted from a stroller. We estimate the cart's motion with visual-inertial odometry (VIO) using panoramic images and inertial measurements. Because the cart and the target robot differ in size, we check doorway widths and turning space against the robot's dimensions before reusing a route.

\subhead{Task Annotation and Motion Recovery.}
A continuous recording can span several navigation tasks. We identify candidate task boundaries from speech transcripts and verify them against the video. We then divide the trajectory into segments and pair each segment with its instruction.

For panoramic recordings, we extract four synchronized views from each frame and retain the camera intrinsics and orientation of each view. After checking scale and camera calibration, we align poses with image timestamps and compute the displacement and change in heading between successive poses in the platform's local frame. Each training example pairs the instruction and visual history with the motion that followed.

\subsubsection{Navigation Data Synthesis in Simulation}\label{sec:navtasks}
\begin{figure}[!ht]\centering
\reportart{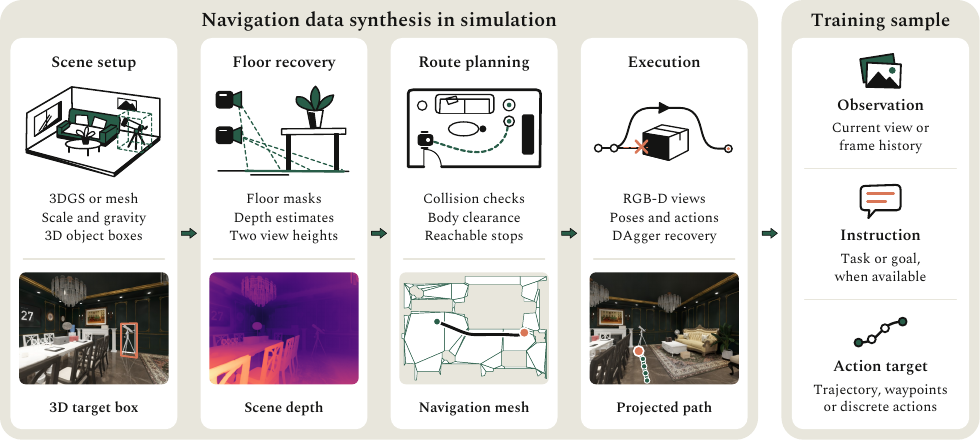}
\caption{\textbf{Navigation data synthesis in simulation.} From left to right, the example shows the 3D bounding box of the telescope, scene depth, a route on the navigation mesh and the subsequent trajectory projected into the camera view. The right panel lists the components of a training sample.}\label{fig:pipeline}
\end{figure}

A field demonstration records the route a particular robot took for a given task. To compare how different robots navigate the same layout or to generate several approaches to one target, we vary task conditions and environmental states independently in simulation while preserving the geometry and appearance of real places. Figure~\ref{fig:pipeline} shows how we turn a 3D scene into navigation training examples.

\subhead{Scene Construction and Annotation.}\label{sec:recon}
To cover diverse layouts and visual environments, we combine a large collection of scenes reconstructed with 3D Gaussian splatting (3DGS)~\cite{kerbl20233d} with our own field recordings. We also screen a large corpus of web videos for indoor walkthroughs suitable for 3D reconstruction and use our Real2Sim pipeline to recover scene geometry and textures.

To generate navigation tasks automatically, we annotate object instances and traversable surfaces in each scene. We combine instance masks from multiple views with scene geometry to locate objects and estimate their 3D bounding boxes. Where furniture obscures the floor, we recover floor boundaries using floor masks from SAM3~\cite{carion2026sam}, depth estimates from Depth Anything~3~\cite{lin2025depth} and renderings from additional viewpoints. These annotations support task sampling and route planning.

\subhead{Simulated Trajectories for Different Embodiments.}\label{sec:routes}
The routes a robot can traverse in a given environment depend on its size and motion constraints. We build a navigation mesh for each embodiment and sample starting poses, viewing directions and candidate stopping positions for each target instance. We check that the robot can reach the stop, see the target from there and follow the route without collisions. This gives us multiple routes to the same target that account for the constraints of each embodiment.

We then introduce moving obstacles and interactive objects. By varying pedestrian motion, furniture layouts and the states of facilities such as elevators, we create tasks that require the robot to yield, wait or operate an object. During execution, the simulator captures synchronized RGB-D views from multiple cameras at 4~Hz. We align these views with object identities, robot poses and control commands by timestamp to supervise both continuous motion prediction and discrete actions.

\subhead{Multi-Task Supervision from Shared Trajectories.}
Several instructions can describe the same trajectory. We generate trajectories separately from instructions so that we can vary how the goal is specified while keeping the observation sequence and action labels fixed.

Consider the approach to the telescope in Figure~\ref{fig:pipeline}. We specify the goal by object category for ObjectNav~\cite{batra2020objectnav}, a reference image for ImageNav~\cite{anderson2018evaluation}, a target position for PointNav~\cite{anderson2018evaluation} or ordered waypoints for PointChain. We also describe landmarks and turns along the route to generate instructions for vision-and-language navigation (VLN)~\cite{anderson2018vision}. Short trajectory segments provide supervision for local motion, while changes in target visibility provide labels for tracking.

\subhead{Interactive Data Augmentation and Agent Trajectories.}\label{sec:vln}
Experts typically steer around obstacles early, so successful demonstrations rarely show how to recover after straying off course or getting stuck. We run the current policy in simulation and use DAgger~\cite{ross2011reduction} to collect corrections at the states the robot reaches. Each example pairs the observation history before takeover with the expert's subsequent actions, such as braking, turning or taking a detour.

For long-horizon tasks, we let a teacher agent explore in simulation and record how it decomposes the task, issues subtask requests and responds to environmental feedback. We pair each request with observations and execution status before and after the subtask. We retain successful trajectories and selected attempts in which the agent correctly identifies and reports failure.

\subsubsection{Navigation Data Synthesis from Web Images and Videos}\label{sec:synthesis}
In addition to reconstructing 3D environments from web videos for simulation, we derive navigation supervision directly from street images and first-person videos. This extends coverage to more real environments without requiring a full 3D model of each scene. Web images and videos rarely include navigation instructions, robot poses or action labels. We recover and describe the camera operator's motion across frames and use the semantics and geometry of individual images to synthesize paths to different goals.

\subhead{Goal-Directed Navigation from Web Images.}
Users often specify destinations by building name, shop sign or object category. The robot must relate these descriptions to places it can reach. A sign, for example, identifies a shop, while the entrance determines where the robot should go.

We use storefronts in Mapillary street images~\cite{neuhold2017mapillary} and object annotations from LocateAnything~\cite{wang2026locateanything} to construct navigation examples across scenes and object categories. We combine target localization, monocular depth estimation and ground segmentation to select candidate stopping positions near each target and generate approaches along connected regions of visible ground.

\begin{figure}[!ht]\centering
\reportart{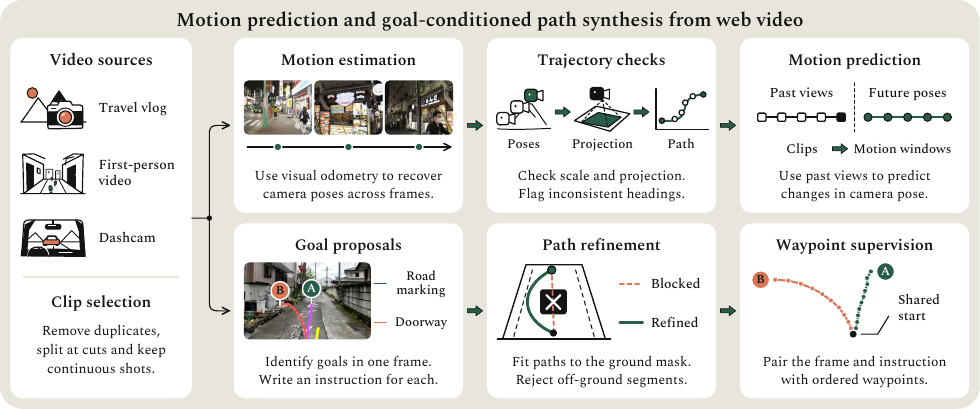}
\caption{\textbf{Motion Prediction and Path Synthesis from Web Video.} The upper branch recovers camera motion from consecutive frames and uses future poses to supervise motion prediction. The lower branch selects a road marking and a doorway in the same frame and generates waypoint labels for each candidate path.}\label{fig:navweb}
\end{figure}

\subhead{Motion Recovery and Captioning in First-Person Video.}
First-person video records both the camera operator's trajectory and how the view changes along the way. We remove duplicate videos, split them at shot boundaries and select clips with continuous motion. We use visual odometry to recover camera poses and align them with object tracks and frame descriptions by timestamp. We check trajectory scale and reprojection and compare the camera heading with the direction of travel.

To connect changes in the view with the language of motion, we use changes in camera pose across frames to generate an ego motion caption for each segment. Each caption describes how the camera operator moves, turns or slows down. We align the captions with their corresponding video frames and interleave frames and text in chronological order. For example, as a person walks down a corridor, slows at a junction and turns right, each set of frames is paired with the caption for that part of the maneuver. The resulting training sequence preserves the order of the actions.

As shown in the upper branch of Figure~\ref{fig:navweb}, we pair past frames with subsequent changes in camera pose to supervise motion prediction. A clip boundary alone does not indicate a stop.

\subhead{Goal-Conditioned Path Synthesis.}
A video typically records a single route through a scene with several possible destinations. At a station, for example, the camera operator may walk toward the escalator. From the same starting point, a robot might receive instructions to take the elevator or the stairs. To teach the model how the instruction affects route choice, we generate candidate paths to different goals from a single frame.

We sample frames at regular intervals and more densely near turns. Given the current frame, a vision-language model identifies stationary objects or locations that can serve as destinations and generates an instruction and a candidate path for each. We use dynamic programming to adjust the waypoints to follow the segmented ground and smooth the turns. Two adjacent waypoints can both lie on visible ground while the line between them crosses an obstacle. We therefore check each segment and reject paths that cross obstacles, ground boundaries or lane boundaries.

We represent each retained path as a sequence of waypoints. Keeping the waypoint labels fixed, we pair the original frame with a brief instruction, a sequence of instructions, a detailed instruction or a path description.

\FloatBarrier
\subsection{Visual Understanding and Reasoning Data}\label{sec:generaldata}
A robot approaching a shop must identify the destination from its sign, locate the entrance relative to its own position and decide when to proceed as pedestrians pass. Navigation trajectories record the actions the robot takes but rarely specify which observations inform those decisions. We use visual question answering (VQA) to supervise these judgments directly.

Spatial questions ask how a target relates to the observer and nearby objects as the viewpoint changes. Driving questions require the model to explain decisions using the road layout, traffic rules and the motion of other road users. General visual data support object recognition, reading and semantic reasoning in open environments.

\subsubsection{Spatial and Embodied VQA}\label{sec:spatial}\label{sec:datasources}
\begin{figure}[!htb]
\centering
\reportart{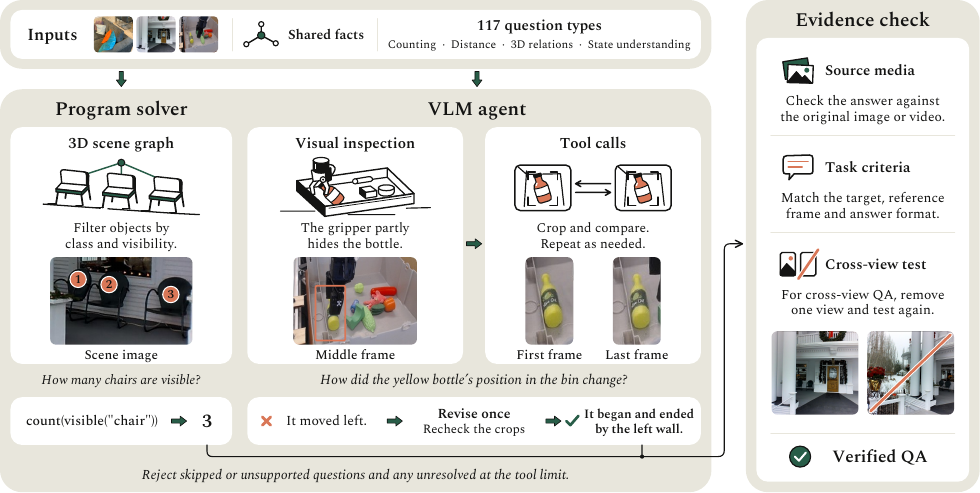}
\caption{\textbf{Agent-Guided Spatial Question Generation.} The program solver and the VLM agent use shared scene facts to generate candidate QA pairs. By comparing two crops, the VLM agent confirms that the yellow bottle is beside the bin's left wall in both the first and last frames.}\label{fig:spatialloop}
\end{figure}

Questions about an object's distance, direction and motion can share its identity and pose but require different observations. Determining whether an object moved, for instance, requires distinguishing its motion from changes in viewpoint or partial occlusion. We organize observations into a shared fact bundle and use the evidence each question requires to guide geometric computation and visual inspection (Figure~\ref{fig:spatialloop}).

\subhead{Data Sources and Scene Representation.}
We combine public QA pairs with questions synthesized from images, ordered views and videos. When adapting a question to a new scene, we preserve the relation it tests and the expected answer format. We then select the relevant objects and derive the answer from the new observations. We generate English and Chinese questions about storefronts using the street images from Section~\ref{sec:synthesis}.

We index facts by source, frame and object instance. For images and videos, we combine captions with batched predictions from visual experts to identify objects and record their attributes and visibility. This allows multiple questions about the same scene to reuse object-level observations while drawing on different geometric and temporal evidence.

We extract object poses and dimensions directly from 3D assets. We also use views rendered from 3DGS scenes. Tracking links each object's masks, boxes, depth, positions and states across frames. We express geometry in a common coordinate frame and record each fact's source, confidence and applicable views or times to distinguish original annotations from tool outputs and model estimates.

\subhead{Agent-Guided QA Generation.}
Given a question type, a vision-language agent checks the original observations and shared facts for sufficient evidence. For questions about distance or direction, a program solver can query the scene graph, compute the answer and record the steps. When the answer depends on a partially occluded region or details visible from another angle, the agent can inspect crops or retrieve additional views.

We draw on the idea of tool-assisted spatial reasoning~\cite{zhou2026spatialcli} to guide question generation. Our agent can use SAM3~\cite{carion2026sam} for instance masks, DA3~\cite{lin2025depth} for depth and VGGT~\cite{wang2025vggt} for camera poses. After each tool call, it updates the shared facts and decides whether to gather more evidence, revise the question or generate a QA pair. If a tool cannot reliably locate an object, the agent can choose other objects in the scene that support the same spatial comparison. The agent revises the question and any answer choices to reflect the new selection. The solver then recomputes the answer from the corresponding geometric evidence.

In Figure~\ref{fig:spatialloop}, a gripper partly obscures the yellow bottle in the middle frame. To check the draft answer ``It moved left,'' the agent compares crops of the first and last frames. Using the bin's left wall as a reference, it revises its answer to ``It began and ended by the left wall.''

\subhead{Question Design and Verification.}
The 117 question types used in joint supervised fine-tuning span five capabilities (Table~\ref{tab:spatialtypes}). We specify the target, reference frame, required visual evidence and answer format for each type and verify candidate pairs against the original observations. For cross-view questions, we remove a view to test whether the question remains answerable without it. We discard questions that the scene cannot support or that remain unresolved when the agent exhausts its tool budget.

\begin{table}
\caption{\textbf{Synthesized Spatial and Embodied VQA by Capability.} The 117 question types used in joint SFT cover five capabilities, from estimating distances to planning robot actions.}\label{tab:spatialtypes}
\centering
\begin{tabular}{ll}
\toprule
\hd{Capability} & \hd{Question Types}\\\midrule
Depth, Distance and Scale & 14\\
Visual Perception and Attribute Understanding & 21\\
Spatial Relations and Multi-View Reasoning & 29\\
Temporal Understanding and Dynamic Reasoning & 21\\
Robotic Manipulation and Task Planning & 32\\\midrule
\hd{Total} & \textbf{117}\\\bottomrule
\end{tabular}
\end{table}

\FloatBarrier
\subsubsection{Driving VQA}\label{sec:ad}
Robots in public spaces must interpret other road users' behavior and traffic rules to decide when to slow down or yield. A driver may slow down because a light is red or because the vehicle ahead is too close. To distinguish these situations, we combine public driving datasets with recordings of specific traffic scenarios and generate descriptions, recommendations and explanations for each event.

\begin{figure}[!htb]
\centering
\reportart{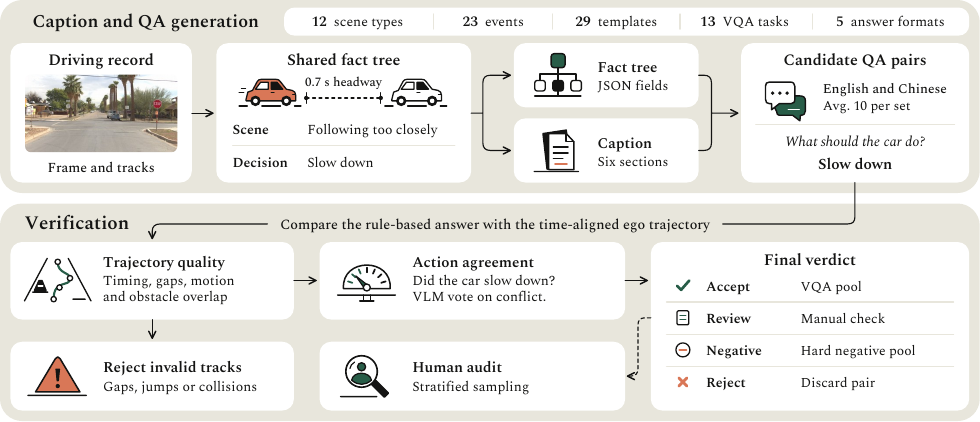}
\caption{\textbf{Driving Data Construction.} A shared fact tree supplies the observations and rules for both captions and visual question--answer pairs. Here, a time headway of only 0.7 seconds behind the lead vehicle warrants slowing down. The recorded trajectory shows whether the ego vehicle actually slowed down.}\label{fig:roadquestions}
\end{figure}

\subhead{Driving Scene Representation.}
We align ego motion, other road users' trajectories and road annotations by timestamp to compute relative distances, relative speeds and time headways. A shared fact tree links these observations to applicable rules so each recommendation can be traced to the road users and conditions involved. In Figure~\ref{fig:roadquestions}, the short time headway indicates that the ego vehicle is following too closely, prompting a recommendation to slow down in its lane. When events coincide, we prioritize them based on safety and traffic efficiency.

\FloatBarrier
\subhead{Scene Captioning and Multi-Task QA.}
A caption describes ego motion, static surroundings, moving objects and traffic controls before explaining the event and the evidence for the recommended maneuver. VQA~\cite{antol2015vqa} draws on the same fact tree, using templates for distance estimation, scene interpretation, maneuver selection and decision explanation.

For a bus lane, we ask which lane is restricted, whether the restriction is in effect and how the vehicle should respond. In this example, while the restriction applies, the recommendation is to leave the lane if already in it and avoid entering otherwise. The same sequence thus supplies separate supervision for lane recognition, rule interpretation and action selection.

\subhead{Verification with Trajectories and Model Judgments.}
A driver may maintain speed even when following too closely warrants slowing down. To check whether the recorded maneuver matches the recommendation, we first discard trajectories with time gaps, implausible motion or collisions. We then compare each remaining maneuver with the rule-based recommendation for the same time interval. An independent vision-language model casts a third vote when the two disagree.

Verified pairs enter the VQA pool, while disputed cases go to manual review. We retain hard negatives separately and discard rejected pairs. Reviewers also audit a stratified sample of candidates offline. We store votes, audit records and verdicts separately from captions so that each decision can be traced to its supporting evidence.

\subsubsection{General Visual Understanding}\label{sec:otherqa}
A stop outside a shop tells us little about whether the robot read the sign or recognized the storefront by its appearance. Public VQA data supervise these judgments directly, even for images without trajectories. TextVQA~\cite{singh2019towards} asks the model to read scene text. VQA~v2~\cite{goyal2017making} pairs the same question with similar images that require different answers, highlighting the visual details that matter.

Visual Genome~\cite{krishna2017visual} links objects to attributes and relations, which GQA~\cite{hudson2019gqa} combines into multi-step questions. For broader coverage of visual instructions and street scenes, large-scale pre-training also includes examples from LLaVA-OneVision~\cite{li2024llava} and ER General and street-scene questions from Mapillary Dense.

\subsection{Data Recipe}\label{sec:mobilityrecipe}
Our navigation training set includes about 500,000 episodes from field recordings, simulation and first-person web videos. One trip to a shop can provide separate examples of turning, yielding and stopping.

\begin{figure}[H]\centering
\reportart{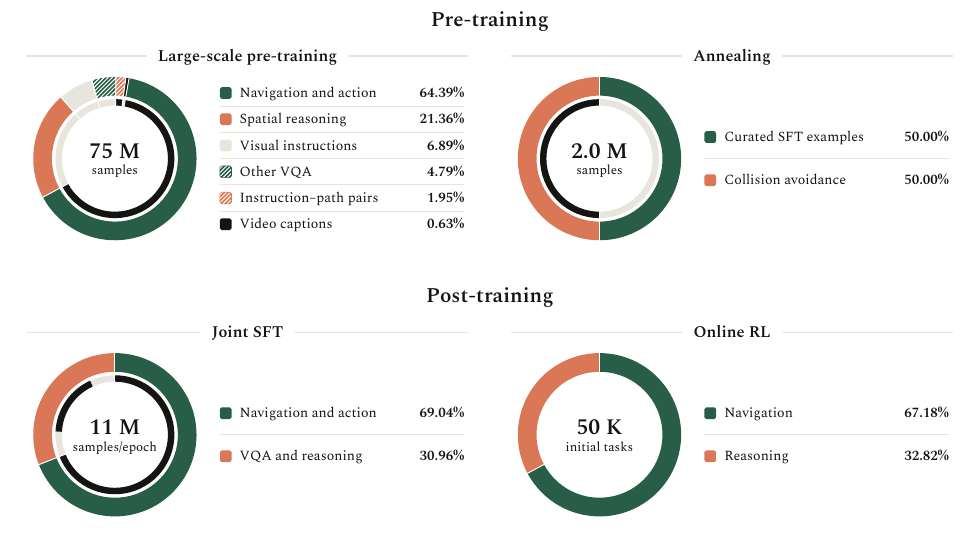}
\caption{\textbf{Training Data by Stage.} The outer sectors show the task distribution within each stage, and the dark inner arcs indicate the fraction of each category labeled by our pipelines. SFT counts refer to estimated samples per epoch after resampling, while RL counts refer to initial navigation and reasoning tasks. All shares use unrounded counts.}\label{fig:mobilityrecipe}
\end{figure}

The same data can also support several training objectives. The web videos in Section~\ref{sec:mobilitydata} supply motion prediction examples, video captions and instruction--path pairs. We group these examples and the visual understanding and reasoning data from Section~\ref{sec:generaldata} by training objective and adjust their sampling proportions across stages. Figure~\ref{fig:mobilityrecipe} shows the resulting task mixtures and the share of each category labeled by our pipelines.

\subhead{Large-Scale Pre-Training.}
To decide how to move, the model must locate targets, understand spatial relations and identify traversable areas. Navigation and action prediction therefore account for most of the roughly 75~M pre-training examples. We complement them with spatial reasoning, visual instruction following, visual question answering and video captioning.

Navigation examples include field and simulation demonstrations, motion recovered from first-person videos and instruction--path pairs synthesized for different goals (Figure~\ref{fig:navweb}). These examples link observations and goals to subsequent motion. Visual understanding tasks directly supervise object recognition, distance estimation and reasoning across views.

\subhead{Annealing.}
Experts usually avoid obstacles early, so routine demonstrations rarely show how to recover after straying off course or getting stuck. To increase coverage of these situations, we mix equal numbers of expert collision-avoidance demonstrations and curated supervised fine-tuning examples, totaling about 2~M samples. The demonstrations show how to brake, turn or detour from the pose the robot has reached. The curated examples retain coverage of target recognition, instruction following and motion prediction.

\subhead{Joint Supervised Fine-Tuning.}
We group the examples by training objective. Navigation and action examples pair observations and instructions with the robot's next actions. VQA and reasoning examples cover general visual questions, spatial relations and driving decisions. For example, the model may need to estimate a target's distance as the viewpoint changes or decide when to yield at an intersection.

The supervised fine-tuning (SFT) pool contains about 14~M examples. After resampling by task, we expect to draw about 10.7~M examples per epoch. Our data pipelines supply the labels for 86.3\% of these examples.

\subhead{Online Reinforcement Learning.}
Online RL starts with 49,914 tasks, comprising 33,530 navigation tasks and 16,384 reasoning tasks. For navigation, the agent interacts with the simulator and receives a reward based on whether it completes the task. For reasoning, we compare the model's answer with a reference answer to compute the reward.

\section{Model Training}\label{sec:training}
We train MoBoT~0.5 in four stages grouped into two phases, pre-training and post-training (Figure~\ref{fig:stages}). Large-scale pre-training and subsequent annealing teach the model to interpret visual observations, predict motion and avoid obstacles. During post-training, joint supervised fine-tuning (SFT) and reinforcement learning (RL) further improve the model's ability to make autonomous decisions in complex environments. To support these stages, we built infrastructure for multimodal data processing, distributed training and online reinforcement learning.

\begingroup
\setlength{\intextsep}{4pt}
\setlength{\parskip}{3pt}
\paperfigure{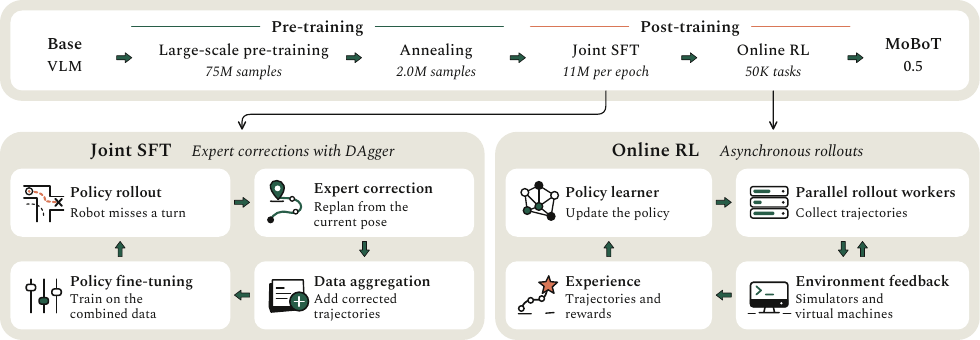}{\textbf{Training stages for MoBoT~0.5.} The SFT count is the expected number of examples per epoch after resampling. The RL count includes both navigation and reasoning tasks. DAgger adds expert corrections to the training set after each rollout round. In online RL, workers collect trajectories and rewards in parallel. On shared devices, rollouts alternate with policy updates. Unfinished episodes resume in the next rollout round.}{stages}

\subsection{Pre-Training}\label{sec:pretraining}
Pre-training teaches MoBoT~0.5 to predict safe, feasible trajectories from task goals and visual observations. We use the same autoregressive objective across two stages and vary the data mixture between them. During large-scale pre-training, we jointly train the model on visual understanding and motion prediction so that it can use its estimates of target locations, spatial relationships and traversable areas to guide its movements. During annealing, we mix expert demonstrations of collision avoidance with curated SFT examples in equal proportions to improve the model's ability to correct its course and avoid obstacles when it deviates from the reference trajectory.

\subsubsection{Large-Scale Pre-Training}\label{sec:large-scale-pretraining}
We formulate visual understanding and motion prediction as next-token prediction tasks. Given instructions and visual observations, the model generates text, target coordinates or a sequence of motion controls as the task requires. We encode coordinates and motion controls as tokens and use each example's annotations to determine which outputs receive supervision.

Navigation demonstrations supervise the robot's actions, while visual understanding tasks supervise the judgments behind those actions. For example, when the robot approaches a shop entrance, a navigation demonstration specifies the next movement and a visual question asks whether the entrance is visible. We train on navigation, spatial reasoning, visual instruction following, visual question answering and video captioning together so the model learns to choose actions based on the target's location and changes in the scene.

For navigation, the model predicts the next movement from the goal, observation history and current views. We specify the goal with an instruction, a reference image or spatial coordinates. We present images along the route in chronological order, followed by the views at the decision point. The model predicts B-spline control points that describe how forward speed and yaw rate vary over time. We label navigation completion separately so the model can distinguish waiting in place from ending a task.

During training, we pack examples of different lengths into a single sequence and choose the optimizer by parameter type. To preserve example boundaries, we reset position indices for each example and mask next-token prediction across boundaries. Muon updates the attention projection and feed-forward weight matrices. AdamW updates embeddings, the output layer, biases and normalization parameters.

\subsubsection{Annealing}\label{sec:annealing}
During annealing, we teach the model to correct its course safely after it deviates from the reference trajectory. A deviation changes the robot's position relative to nearby obstacles, so repeating the actions along the original route can lead to a collision. We pair the observation history leading up to takeover with the expert's evasive actions from the robot's pose at takeover. These demonstrations teach the model to assess collision risk from successive observations and adjust its motion in time.

Annealing retains the motion representation, autoregressive objective and optimizers from large-scale pre-training. We lower the learning rate and continue to train on curated SFT examples for target recognition, instruction following and motion prediction alongside expert demonstrations of collision avoidance.
\endgroup

\subsection{Post-Training}\label{sec:posttraining}
Post-training teaches MoBoT~0.5 to use observations throughout a task to decide where to explore, when to seek another view and when to stop. The model first learns these decisions from demonstrations during joint SFT and then refines its policy through closed-loop RL based on the outcomes of its own decisions.

\subsubsection{Joint Supervised Fine-Tuning}\label{sec:sft}
Joint SFT teaches the model to adapt its actions as its viewpoint and the conditions for safe passage change. For a given instruction, \textbf{navigation demonstrations} show how the robot should act at different locations. \textbf{Spatial questions} teach the model to estimate a target's direction and distance as the viewpoint changes. \textbf{Driving questions} teach it to consider traffic rules and the behavior of other road users when deciding whether to proceed. When the current observations leave a decision unresolved, the model needs to gather more information. We use \textbf{general agent traces} to teach it to select tools and act on their results.

We use \textbf{DAgger}~\cite{ross2011reduction} to teach the model to recover from its own accumulated motion errors over successive training rounds (Figure~\ref{fig:stages}).\label{sec:dagger} In each round, we run the current policy in simulation. When the robot deviates from the reference route, the expert replans from the robot's current pose to the original goal. We pair the observation history up to takeover with the expert's subsequent actions and add the accepted corrections to the training set. We then fine-tune on the combined data and use the updated policy to collect trajectories for the next round.

\subsubsection{Reinforcement Learning}\label{sec:rl}
We base rewards on navigation success and the accuracy of answers to visual questions. In \textbf{simulated navigation}, we reward the model based on the success of the entire episode, teaching it to use observations along the route to decide when to keep searching and when to stop. In \textbf{visual question answering}, we reward agreement with the reference answer to evaluate the model's judgments about spatial relationships and rules governing movement.

In cooperative navigation, the main agent and the subagent collect trajectories together. We freeze the subagent's weights throughout training and update only the main agent's weights. The main agent specifies the goal and completion criteria for each local task. The subagent executes the movement and returns its status and latest observations. The main agent uses this feedback to decide whether to continue, revise the route or stop. The outcome of the full task teaches it to account for deviations during execution.

\begingroup
\setlength{\abovedisplayskip}{5pt plus 1pt minus 1pt}
\setlength{\belowdisplayskip}{5pt plus 1pt minus 1pt}
\setlength{\belowdisplayshortskip}{4pt}
\clubpenalty=10000
We use \textbf{Group Sequence Policy Optimization (GSPO)}~\cite{zheng2025gspo}. For each navigation task, we sample \(G=8\) trajectories from the same initial state. We standardize terminal rewards within the group to obtain \(\widehat A_i=(r_i-\bar r)/(\sigma_r+10^{-6})\).

For each of the main agent's \(T_i\) action tokens in trajectory \(i\), we evaluate the current and pre-update policies on the same history. Let \(p_{it}(\theta)\) and \(p_{it}^{\mathrm{old}}\) denote the respective probabilities of token \(t\). The sequence likelihood ratio is the geometric mean of the token probability ratios
\[
s_i=\left(\prod_{t=1}^{T_i}\frac{p_{it}(\theta)}{p_{it}^{\mathrm{old}}}\right)^{1/T_i}.
\]
Following GSPO-token, we define \(s_{it}\) so that it takes the value \(s_i\) for clipping and its gradient flows only through \(p_{it}(\theta)\). With \(\operatorname{sg}\) denoting stop-gradient, we write
\[
s_{it}=\operatorname{sg}(s_i)\,\frac{p_{it}(\theta)}{\operatorname{sg}(p_{it}(\theta))}.
\]
Long trajectories can span policy updates. We record the sampling probability \(\mu_{it}\) at generation time and recompute \(p_{it}^{\mathrm{old}}\) before the update. We correct for the sampling policy with truncated importance weights \(w_{it}=\min(p_{it}^{\mathrm{old}}/\mu_{it},2)\) and maximize the following objective for each group.
\begin{equation}
\label{eq:gspo}
\mathcal J_{\mathrm{GSPO}}(\theta)
= \frac{1}{G}\sum_{i=1}^{G}\frac{1}{T_i}\sum_{t=1}^{T_i}w_{it}
\min\!\left(s_{it}\widehat A_i,\,
\operatorname{clip}\!\left(s_{it},1-\varepsilon_{\mathrm{low}},1+\varepsilon_{\mathrm{high}}\right)\widehat A_i\right).
\end{equation}
\par\endgroup

We use an \textbf{easy-to-hard curriculum}. Before RL, we give the initial policy the same number of attempts on each task instance. We retain instances with both successes and failures and train on them in descending order of success rate.

\begingroup
\linespread{1.04}\selectfont
\setlength{\parskip}{5pt}
\subsection{Training Infrastructure}\label{sec:infra}
We build our distributed training framework on Megatron Core~\cite{megatron-lm}. Multimodal samples vary widely in computational cost, so we balance the workload across devices. Online reinforcement learning also requires coordination between rollouts in simulation and model training to limit idle time.

\subsubsection{Multimodal Data Pipeline}
\subhead{Data loading.}
Text, images, video and continuous action sequences share a single data pipeline. We can pack fixed datasets offline. For large or growing datasets, we stream shards and pack sequences online. While accelerators process the current batch, CPUs read and decode inputs in parallel and prefetch the next batch. After an interruption, the loader resumes from the saved stream position and packer state.

\subhead{Load balancing.}
Even with equal sample counts, batches containing high-resolution images or long videos can require more computation. We estimate each sample's computational workload from its sequence length and visual token count. We pack samples within batch size and sequence length limits to reduce padding, then distribute the sequences across data parallel ranks by workload to reduce synchronization delays.

\subsubsection{Distributed Training}
\subhead{Hybrid parallelism.}
The vision encoder and language model have different compute and memory requirements, so we configure their parallelism separately. Multimodal pre-training combines data, tensor and pipeline parallelism with fully sharded data parallelism. In mixture-of-experts layers, we use expert parallelism to distribute experts across devices and tune their placement jointly with the other parallel dimensions to reduce communication.

\subhead{Activation memory management.}
Long sequences and high-resolution images increase the memory needed to store activations for backpropagation. For each layer, we weigh access frequency, transfer time and recomputation cost to decide whether to retain activations on the device, offload and reload them on demand, or recompute them during backpropagation. This allows longer sequences or larger microbatches within the same memory budget.

\subsubsection{Online Reinforcement Learning}
\subhead{Asynchronous rollouts.}
Navigation episodes vary in length. While one episode waits for an action to finish or a new frame to render, the inference service advances other episodes. Rollout workers use shared rendering and local frame transfer to shorten environment interactions. They also support real-time quantized inference with four-bit weights and eight-bit activations. Completed trajectories enter a bounded queue for training. Unfinished episodes retain their simulator state and interaction history and resume in the next round.

\subhead{Trajectory batching.}
Long episodes can span several policy updates, so rollout workers record each group's starting policy version and the version used for each action. The trainer groups trajectories by task instance ID. It accepts only complete groups and discards groups whose starting policy is more than four versions behind. Each training rank retrieves the visual tensors for its shard on demand and adjusts microbatch size to text length, image count and valid action token count to control memory use.

\subhead{Rollout scheduling.}
Rollouts and training take turns using device memory. Before training, the scheduler stops admitting new requests and waits for outstanding requests to finish. Once the inference engine releases the memory occupied by weights and caches, the trainer restores model parameters and optimizer state and updates the policy. It then converts the new weights to the inference layout, stages them in host memory and transfers them to the inference replicas in batches. The scheduler starts the next round of rollouts once all replicas have loaded the same weights and restored their key--value caches.
\endgroup

\section{Experiments}\label{sec:experiments}
\begingroup
\clubpenalty=10000
\widowpenalty=10000
\textbf{Route following and goal-directed search place different demands on a navigation policy.}
Route instructions specify landmarks and turns, leaving the robot to determine how far it has progressed. Given only a goal, the robot must also decide where to search and when to stop. We evaluate MoBoT~0.5~Flash and MoBoT~0.5~Lite independently on both tasks. Each model completes the entire episode with a single camera view at each step.

\subsection{Navigation Benchmarks}\label{sec:nav-results}
\begingroup
\setlength{\intextsep}{6pt}
\textbf{Route following with a single camera view.}
We evaluate how well robots follow natural language directions to a destination on the R2R~\cite{anderson2018vision} and RxR~\cite{ku2020room} benchmarks in VLN-CE. Consider the instruction \emph{Turn right at the second junction after the stairs.} The current view may show a junction, but deciding whether to turn requires knowing how many junctions the robot has passed since the stairs. We evaluate Flash and the four general-purpose models in the same in-house harness. At each step, the model selects a goal point in a single camera image, and a local planner guides the robot toward that point.

On both R2R and RxR, Flash outperforms every external navigation specialist with a reported result in Table~\ref{tab:nav}. Only GPT-6 Astra scores higher on either benchmark.

Lite and LightNav-0.5 have nearly identical mean scores. The individual results show why. Lite leads on R2R, while LightNav-0.5 leads on RxR. Lite scores almost equally well on both benchmarks.

\begin{table}[H]
\centering\benchmarkstyle\renewcommand{\rankWidth}{2.65em}
\caption{\textbf{Navigation scores.} The score is the success rate (SR). All results in the six rightmost columns use a single camera view per step. An asterisk (*) marks an in-house re-evaluation. Green shading marks the top three scores per row, darkest to lightest. Ties share a shade.}\label{tab:nav}
\setlength{\tabcolsep}{1.6pt}
\begin{benchmarktable}{Yccc|cYYc|YY}
\hd{Benchmark} &
\benchmarkhead{Compass}{1} & \benchmarkhead{Qwen-}{RobotNav-4B} &
\benchmarkhead{LightNav-}{0.5} &
\benchmarkhead{ABot-}{N1} &
\benchmarkhead{DeepSeek-V4.1-}{Flash-1017} & \benchmarkhead{GPT-6.1}{Sol} &
\benchmarkhead{GPT-6}{Astra} & \benchmarkhead{Qwen3.8-}{Flash-Next} &
\litehead & \flashhead\\
\midrule
VLN-CE R2R & 70.1 & 66.9 & 76.0 & 70.9 & 50.0 & 77.2 & \best{82.0} & 54.2 & \thirdscore{78.9} & \runnerup{80.2}\\
VLN-CE RxR & -- & 71.3 & 82.2 & 73.9 & 56.1 & \thirdscore{84.5} & \best{88.3} & 63.1 & 79.1 & \runnerup{87.5}\\
HM3D-OVON seen & 57.4 & 57.7 & 60.3 & -- & 51.9 & \thirdscore{61.1} & \runnerup{63.9} & 56.1 & \runnerup{63.9} & \best{67.7}\\
HM3D-OVON unseen & 52.2 & 53.1 & 53.8 & -- & 56.4 & 60.5 & \thirdscore{62.1} & 56.7 & \runnerup{64.3} & \best{67.0}\\
HM3D v2 & -- & 75.6 & 82.3 & -- & 73.2 & 79.0 & \thirdscore{84.2} & 74.9 & \runnerup{84.6} & \best{89.6}\\
ABot OVON & -- & -- & 69.3\textsuperscript{*} & 84.9 & 75.8 & \runnerup{91.0} & \best{91.3} & \thirdscore{87.5} & 78.8 & 81.8\\
ABot POI & -- & -- & 2.5\textsuperscript{*} & 77.3 & 55.2 & \runnerup{78.5} & 68.7 & 57.1 & \thirdscore{77.9} & \best{81.6}\\
EVT-Bench STT & -- & 77.4 & \best{90.6} & \thirdscore{90.1} & -- & -- & -- & -- & \runnerup{90.5} & --\\
EVT-Bench DT & -- & -- & \best{81.7} & \thirdscore{67.4} & -- & -- & -- & -- & \runnerup{81.5} & --\\
\end{benchmarktable}
\end{table}

\textbf{Open-vocabulary object search.}
On HM3D-OVON~\cite{yokoyama2024hm3d}, the robot receives only an object category. It must decide where to search first, when to move to another area and where to stop. We evaluate seen and unseen categories separately to assess how well the search policy transfers to target categories absent from training.

Flash leads on both splits. For both Flash and Lite, searches for unseen categories succeed about as often as searches for familiar ones. This suggests that the search behavior transfers to new object categories.

\textbf{Object-goal navigation.}
Flash and Lite take the top two places on HM3D ObjectNav v2, both ahead of GPT-6 Astra, the strongest external baseline. A robot may see a chair across a dining table long before it can reach it. To succeed, it must find a traversable path around the table and stop near the chair.

\textbf{Short-range object search.}
ABot OVON~\cite{gong2026abot} starts each episode at the pose where the target first appears on an HM3D-OVON unseen trajectory. Even with the initial search removed, the robot may see only part of the target and lose sight of it while steering around an obstacle. It must adjust its approach using the last known target position and its own motion.

Both Flash and Lite outperform LightNav-0.5 in our re-evaluation. Field of view matters for this comparison. ABot-N1~\cite{gong2026abot} uses panoramic observations with simultaneous front, left and right views, whereas Flash and Lite see only the current camera direction.

\textbf{Point-of-interest navigation.}
Flash leads on ABot POI~\cite{gong2026abot}, and Lite performs comparably to GPT-6.1 Sol and ABot-N1. Success requires both recognizing the destination and locating its entrance. After spotting a shop sign, the robot must still find the doorway along the storefront and stop less than two meters from it.

\textbf{Pedestrian tracking.}
On EVT-Bench, similar-looking pedestrians reveal the clearest difference between Lite and ABot-N1. The two perform similarly in single-target tracking (STT). Lite retains more of its performance in distracted tracking (DT), where the robot must distinguish the original target from other pedestrians. Lite remains close to the pinhole-camera version of LightNav-0.5~\cite{lightorigins2026lightnav05} in both settings.

\subsection{Spatial Reasoning and Driving Scene Understanding}\label{sec:spatial-driving}
\textbf{Spatial reasoning.}
Planning a movement requires relating the spatial arrangement of objects to the robot's own motion. To go around a table and stop in front of a chair, for example, the robot must locate the chair relative to the table and anticipate where the chair will appear after a turn. We use EvalHub to evaluate how well each model interprets spatial relationships, understands trajectories and plans actions. We use non-circular scoring on MMSI-Bench.

Lite leads RynnBrain on RoboSpatialHome and ranks first on both the multiple-choice and planning tasks in RoboBench (Table~\ref{tab:spatial}). Together these results connect two aspects of spatial reasoning. RoboSpatialHome tests how well a model understands the arrangement of objects in a room. RoboBench planning further requires the model to use scene information to choose a sequence of actions.

\begin{table}[H]
\centering\benchmarkstyle
\caption{\textbf{Spatial reasoning scores.} Green shading marks the top three scores per row, darkest to lightest.}\label{tab:spatial}
\begin{benchmarktable}{*{7}{Y}|Y}
\hd{Benchmark} & \benchmarkhead{Molmo3}{4B} & \benchmarkhead{Molmo2-}{ER-4B} & \benchmarkhead{RoboBrain}{2.5-4B} & \benchmarkhead{RynnBrain}{4B} & \benchmarkhead{Recon2Reason}{Reasoning-4B} & \benchmarkhead{Qwen3.5-4B}{Instruct} & \benchmarkhead{MiMo-}{Embodied-7B} & \litehead\\
\midrule
RoboBench-MCQ & 42.7 & 38.2 & \thirdscore{44.2} & 42.2 & 39.5 & \runnerup{53.4} & 41.3 & \best{58.2}\\
SAT & \runnerup{76.0} & \best{76.7} & 67.3 & 63.3 & 40.0 & \thirdscore{74.7} & 65.3 & 72.7\\
MMSI-Bench & \thirdscore{42.6} & \runnerup{43.1} & 28.1 & 41.4 & 29.5 & 37.6 & 31.3 & \best{47.9}\\
SIBench-mini & \thirdscore{55.3} & 51.6 & 52.9 & 55.1 & 49.9 & \runnerup{56.6} & 53.2 & \best{61.4}\\
SiteBenchImage & 58.2 & 63.9 & 57.6 & \runnerup{73.0} & 58.5 & \thirdscore{70.2} & 62.4 & \best{74.0}\\
ERQA & \thirdscore{49.0} & 48.8 & 42.0 & 42.8 & 37.8 & \runnerup{49.5} & 45.8 & \best{50.8}\\
EmbSpatial & \best{86.3} & 79.0 & 75.1 & 79.3 & 74.8 & \thirdscore{81.1} & 79.6 & \runnerup{85.8}\\
ShareRobot-Traj & 0.0 & 59.9 & \best{83.9} & 63.9 & 47.8 & \thirdscore{71.3} & 55.8 & \runnerup{75.7}\\
RoboBench-Planning & 25.7 & 26.7 & 25.6 & \thirdscore{31.8} & 23.8 & 28.6 & \runnerup{33.9} & \best{34.6}\\
RoboSpatialHome & 50.0 & 43.1 & \thirdscore{54.3} & \runnerup{58.6} & 41.4 & 50.9 & 52.6 & \best{63.4}\\
MindCubeBench & 49.3 & \best{66.8} & 29.4 & \thirdscore{53.5} & 31.9 & 42.5 & 29.8 & \runnerup{54.3}\\
vabench\_point\_box & -- & 6.3 & \thirdscore{33.1} & 3.3 & 20.0 & 30.9 & \runnerup{42.3} & \best{45.2}\\
\end{benchmarktable}
\end{table}

\textbf{Driving scene understanding.}
Driving decisions depend on identifying which visual cues signal a risk. A red light and a narrowing gap to the vehicle ahead may both call for braking, but each decision depends on a different part of the scene. We examine how well the model selects a driving action and answers questions about the scene and its safety implications.

Lite leads on DriveAction EN, LingoQA-val and the NuInstruct reasoning task (Table~\ref{tab:driving}), spanning action selection and scene understanding. WaymoQA helps identify where Lite differs most from MiMo-Embodied-7B on this benchmark. Lite performs similarly on safety questions and on the full set, while MiMo-Embodied-7B scores lower on the safety subset. This widens the lead for Lite on questions about risk.

\begin{table}[H]
\centering\benchmarkstyle
\caption{\textbf{Scores on selected driving benchmarks.} We re-evaluated MiMo-Embodied-7B in-house. Green shading marks the top three scores per row, darkest to lightest.}\label{tab:driving}
\setlength{\tabcolsep}{2pt}
\begin{benchmarktable}{c*{5}{Y}|Y}
\hd{Benchmark} &
\benchmarkhead{MiMo-}{Embodied-7B} & \benchmarkhead{MiMo-}{VL-7B} & \benchmarkhead{Qwen3.5-}{4B} & \benchmarkhead{Qwen-}{Drive-1.0} & \benchmarkhead{Qwen3-}{VL-8B} & \benchmarkhead{ME-VLM}{4B} & \litehead\\
\midrule
DriveAction EN & \runnerup{80.8} & \thirdscore{78.9} & 74.4 & 75.8 & 76.7 & 75.8 & \best{84.6}\\
Drama & \best{76.3} & 51.2 & 60.3 & \thirdscore{69.5} & 67.6 & -- & \runnerup{73.8}\\
LingoQA-val & \runnerup{66.3} & 54.8 & 62.9 & \thirdscore{65.4} & 57.0 & -- & \best{69.1}\\
NuInstruct-reasoningtask & \runnerup{79.2} & 0.7 & \thirdscore{2.1} & 1.1 & 1.7 & -- & \best{83.4}\\
nuScenes-QA & \best{57.1} & 33.9 & 32.0 & 48.5 & 24.5 & \runnerup{54.0} & \thirdscore{49.8}\\
MAPLM & \best{72.1} & 31.0 & 30.7 & 32.0 & 34.6 & \thirdscore{41.1} & \runnerup{64.1}\\
OmniDrive-Mimo & \best{44.6} & 3.1 & 23.5 & \thirdscore{25.5} & 12.3 & -- & \runnerup{30.9}\\
BDD-X-Mimo & \best{50.6} & 5.7 & 5.6 & \thirdscore{12.9} & 4.7 & -- & \runnerup{28.2}\\
coda-lm & \runnerup{68.0} & 31.0 & 61.1 & \thirdscore{65.3} & 57.3 & \best{70.9} & 64.0\\
IDKB & \best{43.7} & 18.9 & 21.7 & 23.3 & \thirdscore{24.0} & -- & \runnerup{39.2}\\
WaymoQA safety & \runnerup{67.4} & -- & 55.5 & \thirdscore{65.6} & 59.9 & -- & \best{70.9}\\
WaymoQA all & \runnerup{69.5} & -- & 58.6 & \thirdscore{69.4} & 60.1 & -- & \best{71.2}\\
VLADBench & 50.0 & -- & \thirdscore{56.3} & \best{59.3} & -- & -- & \runnerup{59.1}\\
\end{benchmarktable}
\end{table}

\endgroup

\noindent\begin{minipage}{\linewidth}\setlength{\parskip}{5pt}
\subsection{Data Scaling for Navigation Tasks}\label{sec:navscale}
We vary the fraction of navigation episodes used during continued pre-training (CPT) of MoBoT~0.5~Lite and apply the same supervised fine-tuning recipe to each checkpoint. The baseline (Base) omits these episodes during CPT.

\begin{figure}[H]
\centering
\reportart{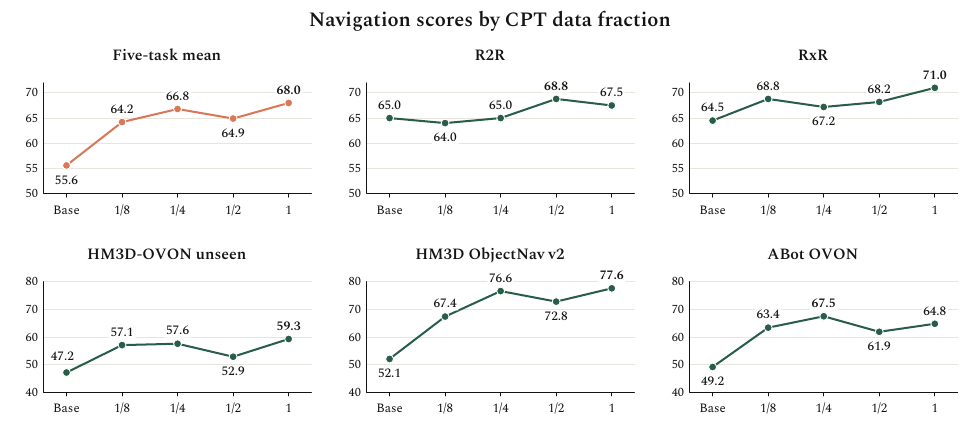}
\caption{\textbf{Navigation scores after fine-tuning MoBoT~0.5~Lite.} The first panel gives the unweighted mean across the five benchmarks. Each panel shows the same five CPT data fractions at equal intervals.}\label{fig:trajectory-scaling}
\end{figure}
\end{minipage}\par

\textbf{Scaling navigation pre-training improves both route following and autonomous search.}
With the same supervised fine-tuning recipe, Lite outperforms the baseline on every benchmark when continued pre-training uses the full set of navigation episodes (Figure~\ref{fig:trajectory-scaling}). After a dip at half scale, the mean reaches its highest value at full scale. RxR, HM3D ObjectNav v2 and the unseen split of HM3D-OVON also reach their individual peaks at full scale.

\textbf{Object search benefits most from additional episodes.}
Gains on each object search benchmark exceed those on either route-following benchmark, with the largest gain on HM3D ObjectNav v2. The starting conditions of the two OVON evaluations help interpret these gains. In ABot OVON, the target is already in view, and the robot must identify it, navigate around obstacles and stop nearby. On the unseen split of HM3D-OVON, the robot must also decide where to search for an object from a category absent from training. Lite succeeds more often than the baseline in both settings, extending the gains from short-range approaches to searches that require exploration.

\subsection{Navigation Scores and Inference Cost}\label{sec:cost}
A navigation policy may call the model many times before reaching its destination. We therefore compare models by their inference cost per episode, averaged over successful and failed episodes. We weight R2R and RxR equally.

\textbf{Lite and Flash lead at different inference budgets.}
Lite has the lowest inference cost per episode in Figure~\ref{fig:cost}. Flash outperforms every model that costs as much or less to run. GPT-6 Astra scores 1.3 percentage points higher than Flash at about 105 times the estimated cost per episode.

\paperfigure{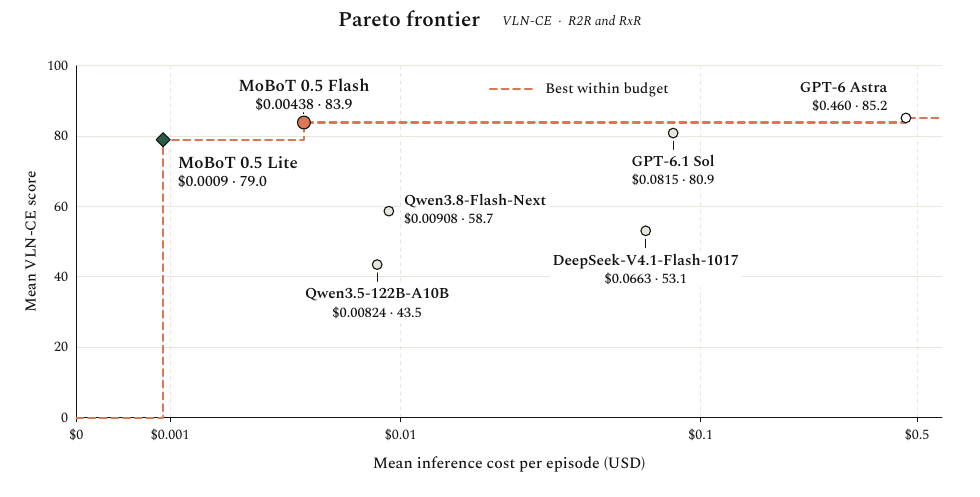}{\textbf{Mean VLN-CE score and inference cost per episode.} The dashed line traces the highest mean score attainable within each budget among the models shown.}{cost}

\textbf{Cost accounting.}
For runs with token logs, we sum charges for uncached input, cache reads, cache writes and output across all calls and retries. We average over successful and failed episodes. Inference costs exclude simulation, low-level control, robot hardware and energy for locomotion.

\textbf{Reading fewer cached tokens accounts for most of the savings.}
On matched routes, Flash reads fewer cached tokens than its base model, Qwen3.5-122B-A10B, and uses fewer uncached input and output tokens. We apply the same input and output rates to both models and price cache reads at 5\% of the uncached input rate. At these rates, Flash reduces inference cost per episode by about 47\%.
\endgroup

\begingroup
\newcommand{\demolabel}{\fontfamily{phv}\mdseries\selectfont}
\newcommand{\demoprompt}{\normalfont\ifdefined\demoChinese\relax\else\itshape\fi
  \fontsize{10}{12}\selectfont\color{black}}
\def\phasegap{5pt}
\def\casegap{9pt}
\def\boardgap{4pt}
\def\examplebreak{\enspace}
\newcommand{\tworowdemo}{%
  \def\phasegap{11pt}\def\casegap{13pt}%
  \def\boardgap{5pt}%
}

\newcommand{\moreexamples}[2]{%
  \par\addvspace{12pt}\noindent{\normalfont\color{black}#1}\examplebreak%
  #2\par\vspace{\boardgap}}
\newcommand{\casephase}[6]{%
  \par\vspace{\phasegap}\noindent
  \begin{minipage}[t]{.63\linewidth}\vspace{0pt}%
    \setlength{\parskip}{0pt}%
    \setbox0=\hbox{\demolabel\fontsize{8}{9}\selectfont #2\quad#3\quad#4}%
    \edef\caseheight{\the\dimexpr\linewidth*13/61+2pt+\ht0+\dp0\relax}%
    \raisebox{0pt}[\caseheight][0pt]{%
      \includegraphics[width=\linewidth]{figures/pdf/cases/#1.pdf}}\par
  \end{minipage}\hfill
  \begin{minipage}[t]{.348\linewidth}\vspace{0pt}%
    \linespread{1}\fontsize{9.2}{10.9}\selectfont\raggedright\setlength{\parskip}{0pt}%
    {\demolabel\color{black}#5\par}\vspace{3pt}#6\par
  \end{minipage}\par}
\newcommand{\caseheading}[1]{%
  \par\nobreak\vspace{\casegap}\noindent{\demoprompt#1\par}\nointerlineskip}
\setlength{\intextsep}{4pt}
\setlength{\parskip}{2pt}

\par\noindent\begin{minipage}{\linewidth}\setlength{\parskip}{1.5pt}
\def\phasegap{3pt}\def\casegap{6pt}
\section{Task Demonstrations}\label{sec:demos}
\vspace{-6pt}
\subsection{Task-Aware Navigation}
We use the MoBoT~Agent~System in all 17 real-world demonstrations. MoBoT~0.5~Flash plans each task and MoBoT~0.5~Lite executes the subtasks. Timestamps indicate elapsed time in each video.

\caseheading{Finding a meeting room for eight.}
\casephase{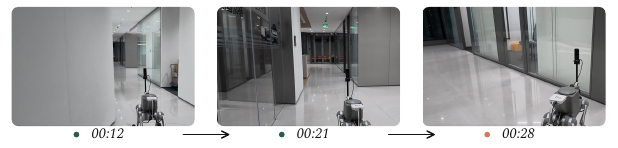}{00:12}{00:21}{00:28}{Identifying a candidate}{The robot passes small tables behind a glass partition and approaches room 17-10. Its sign identifies the room but gives no seating capacity.}
\casephase{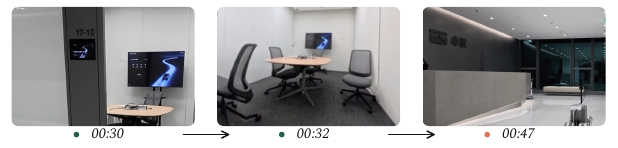}{00:30}{00:32}{00:47}{Checking the seating}{The doorpost obscures part of the table. Moving past it reveals four chairs in the panoramic view, too few for eight visitors. The robot returns to reception.}
\casephase{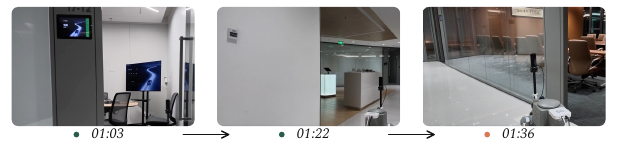}{01:03}{01:22}{01:36}{Continuing the search}{The robot checks both ends of the table in 17-12. The recording ends as it inspects another room behind reception.}

\begingroup
\moreexamples{Executing everyday requests.}{At room 17-10, the robot stops at the door for a delivery (Figure~\ref{fig:demo-goals}) but moves past the doorpost to check seating for eight. On a two-stop route, it waits outside Starbucks before continuing to McDonald's. To take a photograph, it backs up and adjusts the camera angle to frame both the person and the mascot.}
\paperfigure{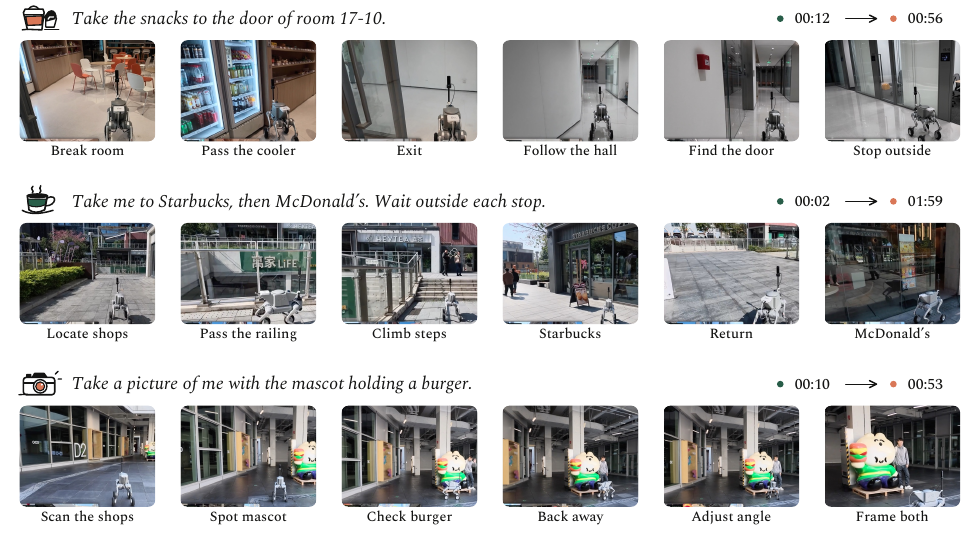}{\textbf{Everyday navigation tasks.} The robot delivers snacks, visits two shops in order and frames a photograph of two subjects.}{demo-goals}
\endgroup

\end{minipage}\par
\noindent\begin{minipage}{\linewidth}\setlength{\parskip}{1.5pt}
\tworowdemo
\subsection{Following People and Routes}
The user asks the robot to follow a pedestrian wearing a brown top and white trousers. As the pedestrian turns and other people enter the scene, the robot must keep track of the same person while finding a path through the crowd.

\caseheading{Following a pedestrian through a crowd.}
\casephase{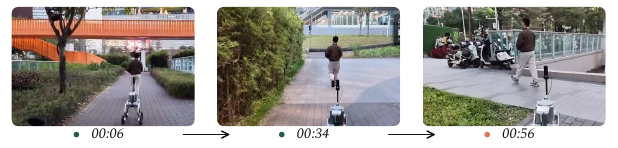}{00:06}{00:34}{00:56}{Following a turn}{The pedestrian walks toward the orange footbridge and turns right at a junction. The robot follows the turn and catches up beside the parked scooters.}
\casephase{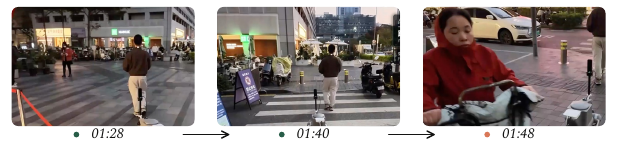}{01:28}{01:40}{01:48}{Passing through a gap}{At the crossing, the pedestrian passes between two bollards. The robot follows through the gap as a rider approaches from the opposite direction.}
\casephase{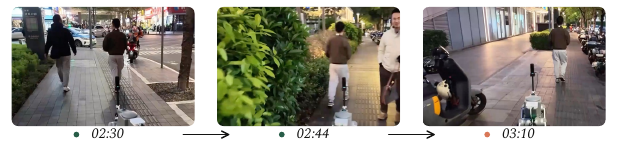}{02:30}{02:44}{03:10}{Distinguishing two walkers}{Another pedestrian in light trousers appears on the left. The robot follows the person in brown as oncoming walkers pass between the hedge and the parked scooters.}

\moreexamples{Following predefined routes.}{In Figure~\ref{fig:demo-guidance}, the robot follows two routes without a pedestrian to guide it. On the sidewalk, it passes the parked scooters and lines up with the crosswalk before heading to the opposite curb. On the garden path, the arrow in the reference image indicates a right turn. The edge of the lawn helps the robot locate that turn in its current view.}
\paperfigure{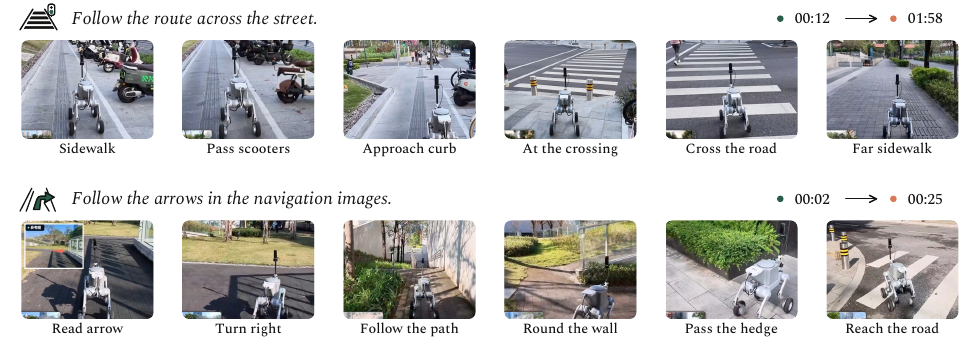}{\textbf{Route following with visual cues.} The robot crosses at the marked crosswalk (top) and follows the turn indicated by the arrow in the inset (bottom).}{demo-guidance}

\end{minipage}\par
\noindent\begin{minipage}{\linewidth}\setlength{\parskip}{1.5pt}
\tworowdemo
\subsection{Map-Guided Navigation}
The floor plan places the gym near an escalator. Two entrances along the route have similar double doors, so the robot checks the signs beside them to identify the gym.

\caseheading{Locating a gym from a floor plan.}
\casephase{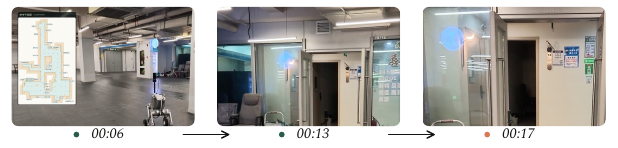}{00:06}{00:13}{00:17}{Checking the first door}{The robot approaches double doors with a red mat. The lettering beside them identifies a coworking space, so the robot leaves the entrance.}
\casephase{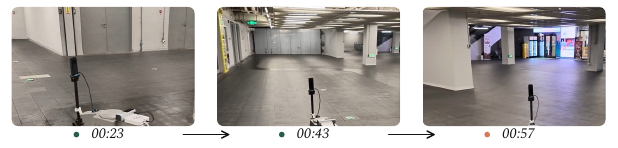}{00:23}{00:43}{00:57}{Returning to the floor plan}{The map places the gym near an escalator. The robot turns past a drinks cabinet and follows the corridor along the glass storefronts.}
\casephase{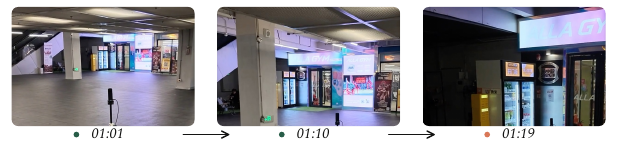}{01:01}{01:10}{01:19}{Confirming the destination}{A lit kiosk stands near the escalator. Beyond it, the robot reaches another pair of doors, this time with a green mat beneath the ALLAGYM sign.}

\moreexamples{Navigating by landmarks.}{The floor plan in Figure~\ref{fig:demo-maps} places the clinic beyond a bend in the corridor. From the escalator, the robot follows the corridor and rounds the corner before the clinic sign comes into view. The massage chairs have no sign of their own. The robot uses the travel agency as a landmark and checks that the chairs are beside it.}
\paperfigure{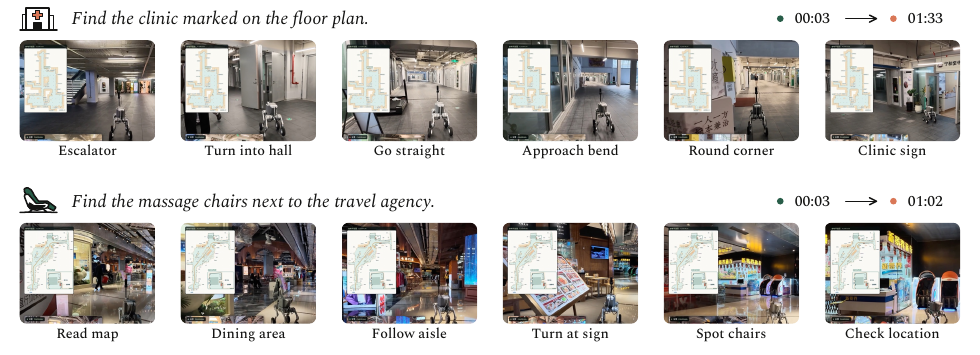}{\textbf{Map-guided navigation.} The floor plan on the left of each frame shows the location of the clinic (top) or the massage chairs (bottom).}{demo-maps}

\end{minipage}\par
\noindent\begin{minipage}{\linewidth}\setlength{\parskip}{1.5pt}
\tworowdemo
\subsection{Fine-Grained Target Search}
Several dark vehicles are parked along the same aisle. To identify the requested Li Auto vehicle, the robot must read the parking numbers and determine which vehicle occupies space 034.

\caseheading{Finding a Li Auto vehicle in space 034.}
\casephase{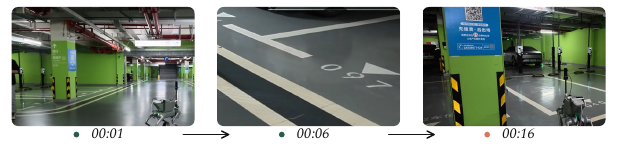}{00:01}{00:06}{00:16}{Establishing a starting point}{The robot approaches a white SUV to read the markings. It finds 096 and 097, then turns toward a green pillar where the next marking appears to read 080.}
\casephase{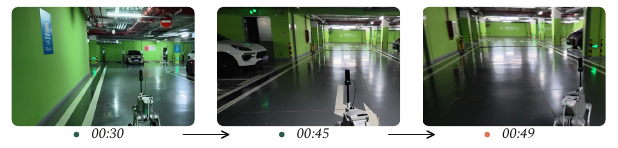}{00:30}{00:45}{00:49}{Revising the search direction}{A reading of 075 suggests that numbers are decreasing. After a right turn, the robot reports 091 and 090. It takes the opening on the left to check the row beyond the wall.}
\casephase{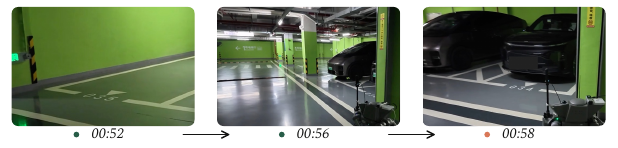}{00:52}{00:56}{00:58}{Checking the hidden bay}{The bay next to 035 is 036, placing 034 on the side hidden by the wall. Around the corner, the painted lines connect 034 to the black Li Auto vehicle on the right.}

\moreexamples{Identifying specific targets.}{The two searches in Figure~\ref{fig:demo-search} require different changes in viewpoint. From the shops, the restroom entrance is out of sight. The robot turns into a side passage and follows the signs to the entrance. In the break room, the cooler is visible from a distance. The robot moves closer to read the labels on the bottom shelf and identify the requested drink.}
\paperfigure{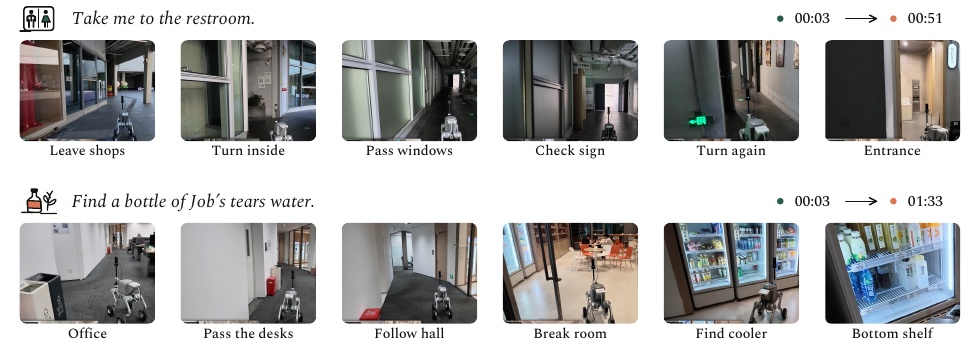}{\textbf{Target identification at close range.} The final frames show the restroom sign (top) and the bottles on the bottom shelf (bottom).}{demo-search}

\end{minipage}\par
\noindent\begin{minipage}{\linewidth}\setlength{\parskip}{1.5pt}
\def\phasegap{5pt}
\subsection{Image-Goal Navigation}
The robot approaches a row of shops from a different angle than the one shown in the reference image. The positions of the plants and stairs relative to the doorway help identify the storefront as the viewing angle changes.

\caseheading{Recognizing a storefront across viewpoints.}
\casephase{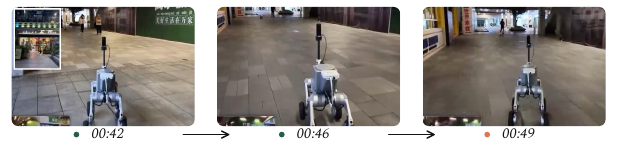}{00:42}{00:46}{00:49}{Reading the reference}{The inset shows plants beside a lit doorway and stairs to its right. From the approach, a row of shops extends along the left side of the passage.}
\casephase{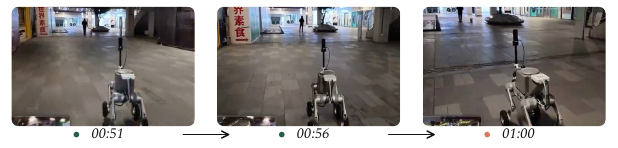}{00:51}{00:56}{01:00}{Changing the viewing angle}{The robot crosses the open plaza and turns beside a low planter. The storefronts initially seen along the passage move out of the center of the frame.}
\casephase{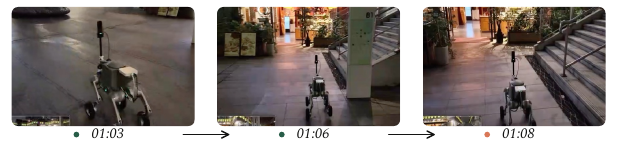}{01:03}{01:06}{01:08}{Checking the layout}{The lit entrance comes into view. As the robot approaches, the plants and the staircase to the right of the door match the arrangement in the photograph.}

\moreexamples{Matching objects and places.}{In Figure~\ref{fig:demo-photos}, several seats in the lobby share the same red color. The robot moves closer to compare their backrests with the one in the photograph. In the plaza, it matches the arrangement of colors on the sculpture. In the corridor, the figures beside the black doorway help distinguish the entrance shown in the reference image.}
\paperfigure{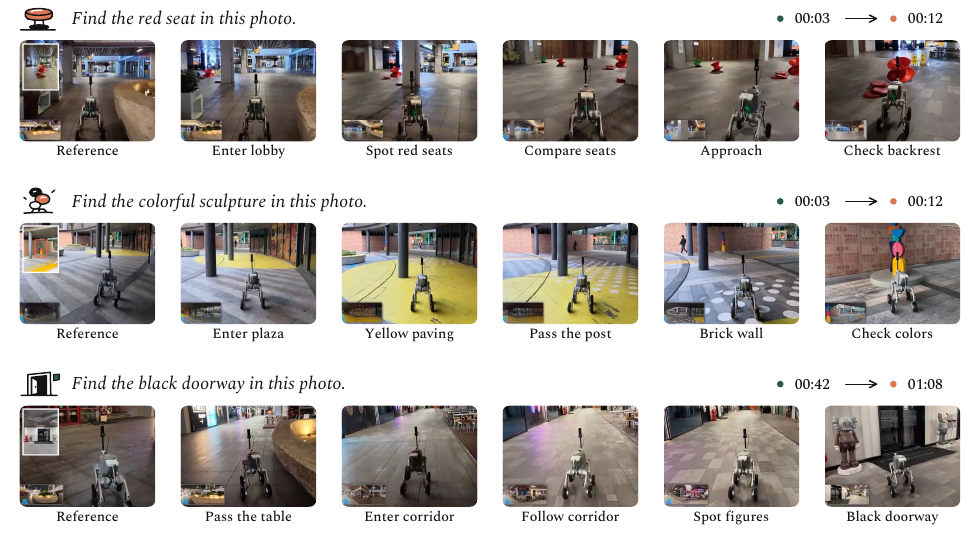}{\textbf{Image-goal navigation.} Each row begins with the reference image for a red seat, a sculpture or a doorway.}{demo-photos}
\end{minipage}\par
\endgroup

\clearpage
\section{Conclusion}\label{sec:conclusion}

We introduced the MoBoT~Agent~System, in which a mobility agent combines spatial reasoning with real-time motion control to navigate autonomously over long horizons. We built a large-scale navigation data pipeline and trained MoBoT~0.5~Flash and MoBoT~0.5~Lite. Both models achieve high navigation success rates at low inference cost, and the system generalizes well to real-world environments.

The mobility agent's autonomy remains limited by its general capabilities and inference efficiency. When needed, a general agent uses external tools to provide information such as reference routes from online maps. To meet latency and cost constraints, the mobility agent running Flash can delegate subtasks that require frequent motion updates to a subagent running Lite.

We aim to make the mobility agent more autonomous and versatile. We will strengthen its general capabilities to eliminate the need for a separate general agent. We will improve inference efficiency to reduce reliance on subagents. We will scale up simulation with more diverse scenes and richer interactions. We will extend MoBoT~0.5's capabilities from mobility to manipulation. \textit{Our ultimate goal is to bridge the digital and physical worlds with a single large multimodal model, enabling robots to accomplish complex real-world tasks autonomously.}

\clearpage
\section*{Author List}
\phantomsection
\addcontentsline{toc}{section}{Author List}\label{sec:author-list}

\noindent All contributors are listed in alphabetical order by their first names.\par

\begingroup\raggedright
\medskip\noindent\textbf{Core Contributors}\enspace{\small\itshape (alphabetical)}\par\smallskip
\noindent Chuangxin~Yuan,
Fan~Zhou,
Guiyong~Zheng,
Guli~Zhang,
Hanpeng~Zhao,
Hao~Jiang,
Jiajun~Fan,
Jianyao~Xu,
Jinyi~Shao,
Kai~Liang,
Kunpeng~Qiu,
Lintao~Liu,
Sunzhu~Li,
Yang~Zhou,
Yifei~Liao,
Yingye~Xin,
Yujie~Wu,
Zekang~Chen\par

\medskip\noindent\textbf{Contributors}\enspace{\small\itshape (alphabetical)}\par\smallskip
\noindent Chengkun~Yang,
Di~Xiu,
Dunbo~Ning,
Fei~Xu,
Hongfei~Li,
Jiajing~Su,
Jianming~Li,
Jinan~Kang,
Jinxiang~Qian,
Jinyao~Zhu,
Ke~Zhuang,
Li~Tang,
Quan~Chen,
Tianlin~Hui,
Wansheng~Yang,
Wenping~Chen,
Yaonan~Fei,
Yongqiang~He,
Zhaoyuan~Zou,
Zheng~Wang,
Zhengyang~Cai,
Zhikai~Zhuang,
Zhimin~Yang,
Zixuan~Huang\par

\medskip\noindent\textbf{Advisors}\par\smallskip
\noindent ChihChung~Chou,
Zichao~Guo,
Kaixuan~Wang,
Xiaozhi~Chen\par

\endgroup

\clearpage
\pdfbookmark[1]{\refname}{references}
\bibliographystyle{unsrtnat}
\providecommand{\ReportBib}{references}
\bibliography{\ReportBib}
\end{document}